\documentclass[letterpaper]{article}
\usepackage[preprint]{aaai2027}
\usepackage[hyphens]{url}
\usepackage{graphicx}
\graphicspath{{figures/}}
\usepackage{natbib}
\usepackage{caption}
\usepackage{amsmath}
\usepackage{amssymb}
\usepackage{amsthm}
\usepackage{booktabs}
\usepackage{array}

\newtheorem{theorem}{Theorem}
\newtheorem{proposition}[theorem]{Proposition}
\newtheorem{lemma}[theorem]{Lemma}
\newtheorem{corollary}[theorem]{Corollary}
\newtheorem{assumption}[theorem]{Assumption}
\theoremstyle{remark}
\newtheorem{remark}[theorem]{Remark}

\title{From Local Scores to Local Laws: Limits and Guarantees of Temporal Locality in Video Diffusion}
\author{Junwei Su\textsuperscript{\rm 1}\protect\thanks{Corresponding authors.},
  Xingyu Xia\textsuperscript{\rm 2},
  Shan Wu\textsuperscript{\rm 2}\protect\footnotemark[1]}
\affiliations{%
  \textsuperscript{\rm 1}University of Science and Technology of China, Hefei, China\\
  \textsuperscript{\rm 2}Hefei University of Technology, Hefei, China\\
  junweisu.cs@gmail.com, wus@hfut.edu.cn\\[.35em]
  \textit{Accepted for publication in the proceedings of the 41st AAAI Conference on Artificial Intelligence (AAAI-27).}
}

\begin{document}
\maketitle
\pagestyle{plain}
\thispagestyle{plain}
\begin{abstract}
Temporally local scores are attractive for long-video diffusion, but local denoising accuracy need
not imply a correct local output law. We locate this implication boundary for
variance-preserving reverse diffusions. First, an exact Gaussian VP counterexample has zero score
residual on an observed coordinate at every time and state, yet a hidden-coordinate perturbation
changes its output marginal. We then prove continuous-time and Gaussian-innovation Euler buffered
finite-propagation bounds. A row-hybrid and coalescing-control argument bounds observed-path TV by
residual energy inside a buffer plus a Poisson-tail propagation factor multiplying controlled
exterior energy; the Euler factor truncates at its finite step cone. For fixed windows the bounds
have no explicit clip-length factor when these quantities are uniform. For Gaussian autoregressive
videos with banded precision and uniform spectral bounds, we prove geometric decay of noised-score
interactions and, for a fixed noise schedule, an end-to-end, clip-length-uniform worst-window TV
rate from \(N(0,I)\) for an oracle, symmetrically precision-truncated reverse Euler sampler.
Full-joint error can accumulate, and its bound carries a \(\sqrt L\) factor. A secondary global
decomposition separates initialization, approximation, temporal truncation, and discretization;
bounding its approximation term by training-law error requires a separate sampler-law transfer
condition. Controlled checks reported in the extended version, using exact Gaussian calculations
and a nonlinear mixture-of-AR score oracle, exhibit the predicted global/local separation and
radius-versus-estimation tradeoff; they are not evidence that current video generators satisfy the
assumptions. The results identify the dynamical control missing between local score accuracy and
local-law convergence.
\end{abstract}

\section{Introduction}
\paragraph{Diffusion-based video generation and why it matters.}
A diffusion video model corrupts a clean clip toward a simple Gaussian reference and learns a
time-dependent score-equivalent denoising field that guides the reverse dynamics back to a video
distribution \citep{sohldickstein2015deep,song2019ncsn,ho2020ddpm,song2021sde}. Building on
latent image diffusion \citep{rombach2022ldm}, this framework underlies latent, space--time, and
motion-aware video generators
\citep{ho2022video,ho2022imagenvideo,blattmann2023videoldm,guo2024animatediff,
bartal2024lumiere}. It is important because video extends generation from static appearance to
motion, interaction, and scene evolution. It also creates a scaling problem: the state dimension
and cost of global temporal coupling grow with clip length, motivating sparse, windowed, or local
computation in long-video systems
\citep{harvey2022flexible,kim2024fifo,zhang2025sliding,melnik2024videodiffsurvey}.

\paragraph{How video differs from image diffusion.}
For convergence theory, the salient difference is not a new diffusion equation but a new
length-indexed regime. An image is one spatial random field; a video is an ordered family of frame
blocks whose temporal length \(L\) may grow. Both are high-dimensional and structured, but video
accuracy must distinguish the complete \(L\)-frame joint law from the law of a fixed temporal
window. Full-video error can accumulate with \(L\), while bounded-size window marginals can remain
stable. Moreover, repeated reverse-time updates can transmit an error from hidden frames into the
window being evaluated. Here each frame is one block that may contain an arbitrary spatial latent
tensor, so ``local'' means temporally local rather than within-frame local.

\paragraph{Gap in existing convergence analysis.}
Generic diffusion bounds remain valid after vectorizing a video in \(\mathbb R^{Ld_f}\)
\citep{lee2022polynomial,benton2024dlinear,chen2023sampling,li2024oddt}, but they control a
global law and generally retain ambient-dimension or clip-length dependence. Projecting such a
bound does not explain when a fixed-window law is uniform in \(L\). Localized score theory instead
studies statistical or approximation benefits \citep{gottwald2025localized}, while the closest
fixed-patch comparison assumes dynamic quasi-locality and spatially weighted rollout error
\citep{xi2026local}. What remains unresolved is this implication in observed-window path and
endpoint TV under explicit finite-range reverse dynamics, including its Euler analogue and a class
with end-to-end structural verification: when does temporally local score accuracy imply temporally
local output-law accuracy? Table~\ref{tab:closest_scope} sharpens this distinction without claiming
priority for localized score learning or fixed-patch evaluation.

\begin{table*}[t]
\centering
\small
\setlength{\tabcolsep}{1mm}
\begin{tabular}{>{\raggedright\arraybackslash}p{.13\textwidth}
                >{\raggedright\arraybackslash}p{.20\textwidth}
                >{\raggedright\arraybackslash}p{.28\textwidth}
                >{\raggedright\arraybackslash}p{.31\textwidth}}
\toprule
Analysis & Primary target & Main structural premise & Distinct scope \\
\midrule
\citet{gottwald2025localized}
& Learned full-law sampling and statistical error
& Sparse graphical locality; localization under strong log-concavity
& Sample-complexity/localization tradeoff; no observed-window propagation or Euler analysis \\
\citet{fu2025diffusiontransformer}
& Distribution learning for Gaussian-process sequences
& Covariance decay plus transformer approximation
& How attention learns spatiotemporal dependence; not a local-marginal stability comparison \\
\citet{xi2026local}
& Size-uniform fixed-patch bounded-Lipschitz error
& Dynamic quasi-locality and spatially weighted error on learned rollouts
& Continuous-time weak local comparison; quasi-local propagation is assumed \\
This paper
& Fixed-window path and endpoint TV; Gaussian reverse Euler
& Finite-range drift influence and controlled residuals; banded precision for verification
& Exact hidden-coordinate obstruction, continuous/discrete buffered bounds, and worst-window
Gaussian Euler rate \\
\bottomrule
\end{tabular}
\caption{Scope relative to the closest locality analyses. The contributions are complementary:
our claims concern the implication from local residuals to local output laws, not priority for
localized score learning or for fixed-patch evaluation.}
\label{tab:closest_scope}
\end{table*}

\paragraph{Challenges in extending convergence analysis to video.}
Four obstacles make the local-law question nontrivial. First, projecting a coupled reverse
diffusion does not produce a closed diffusion; hidden-frame drift errors can feed back into an
observed window. Second, denoising error is measured under forward noising marginals, whereas a
learned sampler visits its own rollout law \citep{zhou2026stability}. Third, terminal initialization
and time discretization remain separate error sources
\citep{fassina2026initialization,kloeden1992numerical}. Fourth, overlapping windows cannot be
treated as independent subsystems, and a length-uniform result requires influence, noise, residual,
and regularity constants to remain uniform in both window position and \(L\). For fixed radius
\(w\), the target is therefore a bound on
\(\sup_L\max_\ell\mathrm{TV}(P^L_{I_\ell^{(w)}},q^L_{I_\ell^{(w)}})\) whose score radius and step
count need not grow with \(L\).

\paragraph{Results, contributions, and implications.}
Our results follow an obstruction--repair--verification chain.
\textbf{(i)} Proposition~\ref{prop:local_residuals_insufficient} gives an exact Gaussian VP example
with zero observed-coordinate score residual at every time and state but positive output-marginal
TV, proving that local residual control alone is insufficient.
\textbf{(ii)} Theorem~\ref{thm:buffered_finite_propagation} bounds continuous-time observed-path TV
by residual energy inside a buffer plus controlled exterior energy damped by a Poisson propagation
tail; Corollary~\ref{cor:derived_quasilocality} derives a factorial path-TV drift-perturbation
modulus under common initialization. Theorem~\ref{thm:buffered_euler_main} gives the
Gaussian-innovation Euler analogue
and an exact finite-step cutoff for sufficiently distant drift perturbations introduced during the
finite chain, while
Corollary~\ref{cor:training_law_local} gives a sufficient density-ratio condition for transferring
forward denoising error to the controlled rollout. For fixed windows these bounds have no explicit
\(L\) factor when their stated quantities are uniform.
\textbf{(iii)} Theorem~\ref{thm:gaussian_ar_temporal_locality} proves geometric noised-score
localization for banded-precision Gaussian autoregressive videos. Theorem~\ref{thm:gaussian_local_sampler}
then verifies sampler stability directly, giving the end-to-end oracle rate
\(\mathsf D_{\max}^{(w)}\lesssim\sqrt{m_wd_f}(a_1^2+\rho^R+T^{-1})\), where \(m_w=2w+1\),
independent of \(L\). At a fixed noising horizon, \(a_1^2\) is the initialization floor; the
full-joint upper bound retains \(\sqrt{Ld_f}\).
\textbf{(iv)} Proposition~\ref{thm:vp_video_concrete} provides a secondary global accounting of
initialization, approximation, truncation, rollout transfer, and discretization. Together, the
results show that local receptive fields and local denoising accuracy can yield local-law
guarantees when accompanied by suitable propagation and training-to-rollout control.

\paragraph{Scope and limitations.}
This is a theory paper, not an empirical study of real-video datasets or contemporary pretrained
generators. The exact Gaussian calculations and low-dimensional nonlinear score-oracle diagnostics
are controlled mechanism checks, not empirical validation of the assumptions. The general results
remain conditional, and the fully end-to-end verification is Gaussian and oracle. Spatial dimension
is hidden inside frame-block constants, while fixed-window TV does not certify clip-wide events,
long-range semantics, perceptual quality, or prompt alignment. The paper therefore supplies a
diagnostic foundation rather than a certificate for current systems or a new architecture; complete
proofs and controlled-check details appear in the extended version.

\section{Structured VP Video Diffusion}
Write an \(L\)-frame video as
\[
X=(X^{(1)},\ldots,X^{(L)})\in(\mathbb R^{d_f})^L,\qquad d_v=Ld_f,
\]
and let \(q_0^{\mathrm{vid}}\) be its data law. The VP forward process is
\begin{equation}
dX_\tau=-\tfrac12\beta(\tau)X_\tau\,d\tau+\sqrt{\beta(\tau)}\,dW_\tau,
\qquad X_0\sim q_0^{\mathrm{vid}},
\label{eq:vp_forward_main}
\end{equation}
where \(0<\beta_{\min}\le\beta(\tau)\le\beta_{\max}\), and \(q_\tau^{\mathrm{vid}}\)
denotes the law of \(X_\tau\). Its score is block decomposed as
\[
s_\tau^\star(x)=\nabla_x\log q_\tau^{\mathrm{vid}}(x)
=(s_{\tau,1}^\star(x),\ldots,s_{\tau,L}^\star(x)).
\]
The reverse drift associated with a score field \(\sigma\) is
\(b_\tau^\sigma(x)=\frac12\beta(\tau)x+\beta(\tau)\sigma_\tau(x)\), with reverse time understood
\citep{anderson1982reverse,haussmann1986time,song2021sde}.

\begin{assumption}[Reverse-process regularity]
\label{ass:score_regular}
For every \(\tau>0\), \(q_\tau^{\mathrm{vid}}\) has a strictly positive differentiable density
and the displayed score denotes a regular version of its logarithmic gradient. The forward law
has the regularity required for the exact reverse-time identity on every \([\epsilon,1]\), and the
resulting reverse marginals converge in TV to \(q_0^{\mathrm{vid}}\) as \(\epsilon\downarrow0\).
For every \(\sigma\in\{s^\star,s^{\star,(r)},\widehat s\}\) used below, the reverse SDE initialized
from \(q_1\) or \(\pi_1\) is well posed, its law is absolutely continuous with respect to the
comparison processes used in the proofs, and
\[
\int_0^1\mathbb E\|\sigma_\tau(Y_\tau)\|^2d\tau<\infty.
\]
For each drift replacement, the corresponding stochastic exponential is a true martingale
(for example, Novikov's condition holds), so the stated Girsanov identity is valid.
\end{assumption}
Standard local-Lipschitz and linear-growth conditions on a controlled tube are sufficient. We state
the assumption at the process level because the analysis needs only well-posedness,
square-integrability, and the validity of the time-reversal and Girsanov changes of measure
\citep{liptser2001statistics}. The
second-moment condition introduced below is used only for terminal-prior mismatch.

For temporal radius \(r\) and \(\tau>0\), take the canonical regular version of the optimal local
projection
\begin{equation}
s_{\tau,\ell}^{\star,(r)}(x_{\ell-r:\ell+r})
:=\nabla_{x^{(\ell)}}\log q_{\tau,I_\ell^{(r)}}(x_{I_\ell^{(r)}}),
\label{eq:r_local_score}
\end{equation}
where \(q_{\tau,I_\ell^{(r)}}\) is the corresponding marginal density and boundaries are
truncated. The marginal-score identity makes this equal to
\(\mathbb E[s_{\tau,\ell}^\star(X_\tau)\mid X_{\tau,I_\ell^{(r)}}]\), \(q_\tau\)-a.s.\
\citep{gottwald2025localized}; endpoint
law statements use the TV limit above, while this score identity is used only for \(\tau>0\)
(the time integrals ignore the single endpoint). Stack these blocks into \(s_\tau^{\star,(r)}\), and define
\begin{align}
\varepsilon_{\mathrm{score}}^2
&:=\int_0^1\mathbb E_{q_\tau}
\|\widehat s_\tau(X_\tau)-s_\tau^\star(X_\tau)\|^2d\tau,
\label{eq:score_error_full}\\
\varepsilon_{\mathrm{app}}^2(r)
&:=\int_0^1\mathbb E_{q_\tau}
\|\widehat s_\tau(X_\tau)-s_\tau^{\star,(r)}(X_\tau)\|^2d\tau,
\label{eq:approx_error_full}\\
\varepsilon_{\mathrm{tail}}^2(r)
&:=\int_0^1\mathbb E_{q_\tau}
\|s_\tau^\star(X_\tau)-s_\tau^{\star,(r)}(X_\tau)\|^2d\tau.
\label{eq:tail_error_full}
\end{align}
When \(\widehat s\) is radius-\(r\) measurable, conditional-projection orthogonality gives
\(\varepsilon_{\mathrm{score}}^2=\varepsilon_{\mathrm{app}}^2(r)
+\varepsilon_{\mathrm{tail}}^2(r)\). Our rate below follows this non-overlapping split.
Here and below all scores in these expectations are evaluated at \(X_\tau\). Write
\(I_\ell^{(r)}=\{j:|j-\ell|\le r\}\) and \(m_r=2r+1\). The conditional expectation in
\eqref{eq:r_local_score} is the unique \(L^2(q_\tau)\)-optimal radius-\(r\) predictor; ``optimal''
here refers to projection error, not to a minimax rate.

\begin{assumption}[Temporal structure for tail instantiation]
\label{ass:temporal_structure}
For explicit tail bounds, at least one of the following holds. \textup{(i)} The score has exact
radius \(r\): \(s_{\tau,\ell}^\star(x)=F_{\tau,\ell}(x_{\ell-r:\ell+r})\). \textup{(ii)} Its block
influence decays: there are \(M<\infty\) and \(\rho\in(0,1)\) such that
\[
\|s_{\tau,\ell}^\star(x)-s_{\tau,\ell}^\star(y)\|
\le M\sum_{j=1}^L\rho^{|\ell-j|}\|x^{(j)}-y^{(j)}\|.
\]
\end{assumption}
Exact locality is an idealized finite-range condition. Pointwise decay is weaker than the
conditional-residual estimate needed by \eqref{eq:tail_error_full}; an additional mixing argument,
or the Gaussian structure proved later, is required to pass from one to the other.

The normalized local-window discrepancy is
\begin{equation}
\mathsf D_{\mathrm{loc}}^{(r)}(P,Q)
:=\frac1L\sum_{\ell=1}^L
\mathrm{TV}\!\left(P_{\ell-r:\ell+r},Q_{\ell-r:\ell+r}\right).
\label{eq:local_window_metric}
\end{equation}
For a stronger worst-window criterion, define
\begin{equation}
\mathsf D_{\max}^{(r)}(P,Q)
:=\max_{1\le\ell\le L}
\mathrm{TV}\!\left(P_{\ell-r:\ell+r},Q_{\ell-r:\ell+r}\right).
\label{eq:max_window_metric}
\end{equation}
The first metric asks whether a typical fixed-radius marginal is correct, while the second controls
every window and addresses the risk that temporal averages hide localized failures, a concern also
studied in temporal link prediction \citep{su2025temporal}. Both are weaker than full-video TV, but
neither metric alone justifies charging only local drift errors.

\begin{remark}[Spatial blocks and conditioning]
Each frame block may contain an entire spatial latent tensor, so within-frame computation need not
be local. A prompt or other exogenous condition \(C\) can enter every drift: if the two samplers use
the same law of \(C\) and the stated influence, energy, and regularity bounds hold uniformly in
\(C=c\), applying the results conditionally and then using convexity of TV gives the same bound
after averaging over \(C\). This extension does not make the constants spatial-dimension-free or
turn fixed-window TV into a guarantee on semantics or perceptual quality.
\end{remark}

The learned reverse Euler sampler, initialized from \(\pi_1=N(0,I_{d_v})\), is
\begin{equation}
Y_{n-1}=Y_n+h\!\left[\tfrac12\beta(\tau_n)Y_n+
\beta(\tau_n)\widehat s_{\tau_n}(Y_n)\right]
+\sqrt{\bar\beta_nh}\,\xi_n,
\label{eq:vp_euler_sampler}
\end{equation}
where \(h=T^{-1}\), \(\tau_n=n/T\),
\(\bar\beta_n=h^{-1}\int_{\tau_{n-1}}^{\tau_n}\beta(u)du\), and
\(\xi_n\sim N(0,I_{d_v})\). For a terminal law \(\nu_1\), let
\(P_{T,\nu_1}(\sigma)\) and \(P_{\infty,\nu_1}(\sigma)\) denote the generated Euler and
continuous reverse-SDE laws driven by score field \(\sigma\).
The notation records the initialization because \(P_{T,\pi_1}\) is the implemented sampler, while
\(P_{\infty,q_1}(s^\star)=q_0\) is the exact reverse identity. Suppressing this distinction would
obscure which path law supports each score expectation; \eqref{eq:vp_euler_sampler} is an
Euler--Maruyama discretization of the reverse SDE \citep{kloeden1992numerical,song2021sde}.

\section{When Local Residuals Control Local Laws}
Projection alone does not permit Girsanov to charge only projected drift coordinates. Path-space
relative entropy sees the complete drift perturbation before any data-processing map is applied;
projecting only at the terminal time cannot retroactively remove exterior coordinates from that
cost. More seriously, the exterior perturbation may change the observed marginal itself.
Writing \(\delta=b-\widetilde b\), the tempting implication is therefore false:
\begin{equation}
\delta_I(t,x)\equiv0\ \text{for all }(t,x)
\quad\nRightarrow\quad P_I^b=P_I^{\widetilde b}.
\label{eq:false_local_implication}
\end{equation}

\begin{proposition}[VP hidden-coordinate feedback]
\label{prop:local_residuals_insufficient}
Let \(q_0=N(0,\Sigma_0)\) with
\(\Sigma_0=[\begin{smallmatrix}1&\rho\\\rho&1\end{smallmatrix}]\), \(0<\rho<1\), and let
\(q_\tau=N(0,\Sigma_\tau)\) be its marginals under the VP process
\eqref{eq:vp_forward_main}. Write \(Q_\tau=\Sigma_\tau^{-1}\), so the exact score is
\(s_\tau^\star(x)=-Q_\tau x\). For \(c\ne0\), define the perturbed score
\(\widehat s_\tau(x)=s_\tau^\star(x)+ce_2\). Reverse processes driven by \(s^\star\) and
\(\widehat s\), from the same \(q_1\), have zero score residual on observed coordinate
\(I=\{1\}\) at every time and state, but their coordinate-one output marginals have positive TV.
Both fields are scores of Gaussian densities at every \(\tau\).
\end{proposition}

Indeed, the two linear reverse processes have equal covariances. In the eigenvectors
\(v_\pm=(1,\pm1)/\sqrt2\), their reverse-time drift eigenvalues are
written using \(a_\tau=\exp\{-\tfrac12\int_0^\tau\beta(s)ds\}\) as
\(A_\pm(u)=\beta(1-u)\{\tfrac12-[1\pm a_{1-u}^2\rho]^{-1}\}\). Their output mean difference obeys
\[
\begin{aligned}
m_1(1)=\frac c2\int_0^1\!\beta(1-v)
\bigl[&e^{\int_v^1A_+(u)du}\\[-2pt]
&{}-e^{\int_v^1A_-(u)du}\bigr]dv\ne0,
\end{aligned}
\]
because \(A_+(u)>A_-(u)\). The observed marginals are therefore Gaussians with equal variance and
different means. This is an exact VP baseline with a pointwise score-compatible
hidden-coordinate perturbation. The perturbed fields are density scores at each time, but need not
be the forward-noised scores of one fixed data law; learned scores need not have that time
consistency either. The example does not say that local architectures must fail. It rules out
coordinate-restricted score error as a sufficient proof principle for local-law correctness.

The obstruction can be overcome without requiring every overlapping window to be a closed
subsystem. The following comparison uses a different full-state hybrid for each observed window.
Error inside the buffer is paid directly. Exterior error is paid only after enough finite-range
interaction hops to reach the window, but it must still be controlled under the relevant rollout.
For \(q\ge0\), write \(\Theta_q(z)=\sum_{k=q}^\infty z^k/k!\).

\begin{theorem}[Buffered finite-propagation]
\label{thm:buffered_finite_propagation}
On a chain of frame blocks, consider two reverse diffusions with common initial law and common
state-independent block-diagonal noise \(\sigma(t)\), whose drifts are \(b\) and \(\widetilde b\).
Assume the original, row-hybrid, and controlled coupled systems used in the proof admit unique
nonexplosive laws, the displayed control energies are finite, and both Girsanov stochastic
exponentials are true martingales.
Assume \(s_\sigma:=\sup_{t,j}\|\sigma_j(t)^{-1}\|_{\mathrm{op}}<\infty\). Suppose \(b\) has
range \(R\ge1\) and block influences \(a_{ij}(t)\) satisfying
\begin{align*}
\|b_i(t,x)-b_i(t,y)\|&\le\sum_j a_{ij}(t)\|x_j-y_j\|,\\
a_{ij}(t)&=0\quad\text{if }|i-j|>R,\\
\sup_{t,i}\sum_j a_{ij}(t)&\le\kappa.
\end{align*}
For an observed set \(I\) and buffer \(J\supset I\), let
\(q=\lceil d(I,J^c)/R\rceil\), \(\delta=b-\widetilde b\), and define the row hybrid
\(c_i=b_i\) on \(J\) and \(c_i=\widetilde b_i\) on \(J^c\). On a common initial state and
Brownian path, let \(X\) solve the \(b\)-system and let \(Z\) solve the \(c\)-system with added
control \(\sigma_i u_i\), where
\[
u_i(t)=\sigma_i(t)^{-1}\{b_i(t,X_t)-c_i(t,Z_t)\}\mathbf 1_{\{i\in I\}}.
\]
Set
\begin{align*}
\mathcal E_J^2&=\mathbb E_{\widetilde b}\int_0^H
\sum_{j\in J}\|\sigma_j^{-1}\delta_j(t,Y_t)\|^2dt,\\
\mathcal E_{J^c}^2&=\int_0^H\sup_{j\notin J}
\mathbb E_{\mathbb P}\|\delta_j(t,Z_t)\|^2dt,
\end{align*}
where \(Y\) is the uncontrolled \(\widetilde b\)-diffusion and \(\mathbb P\) is the law of the
controlled coupling. Write \(\mathbf P_I^b\) and \(\mathbf P_I^{\widetilde b}\) for the observed
path laws. Under the stated conditions, these path laws, and hence their terminal marginals, satisfy
\begin{equation}
\mathrm{TV}(\mathbf P_I^b,\mathbf P_I^{\widetilde b})
\le\tfrac12\mathcal E_J
+\tfrac12s_\sigma\sqrt{|I|}\,\Theta_q(\kappa H)\mathcal E_{J^c}.
\label{eq:buffered_stability_summary}
\end{equation}
For fixed-size, or uniformly bounded-size, observed windows \(I\), the display has no explicit
clip-length factor; it is uniform over a family of lengths whenever the influence, noise,
residual-energy, and regularity quantities are uniform in \(L\). Moreover,
\(\Theta_q(z)\le e^zz^q/q!\).
\end{theorem}

Here \(d(I,J^c):=\min_{i\in I,j\notin J}|i-j|\). If \(J^c=\varnothing\), set this distance to
infinity and the exterior term to zero. Thus the propagation multiplier is bounded factorially in
the hop distance when \(\kappa H\) is fixed; the theorem does not make the exterior energy small.
Applying the theorem at every center and averaging gives \(\mathsf D_{\mathrm{loc}}^{(w)}\) bounded
by the average right-hand side of \eqref{eq:buffered_stability_summary}; a uniform bound over
centers therefore controls the worst window as well as the average window.

For the proof, form a full-system row hybrid that uses \(b\) on \(J\) and \(\widetilde b\)
outside. For the corresponding full path laws, Girsanov gives
\[
D_{\mathrm{KL}}(\mathbf P^{\widetilde b}\|\mathbf P^c)
=\tfrac12\mathcal E_J^2.
\]
The controlled process coalesces the coordinates in \(I\) with the \(b\)-process. Let
\(\mathbf P^{Z,\mathrm{ctrl}}\) be its \(Z\)-marginal path law. A second change of measure and data
processing give
\begin{align*}
D_{\mathrm{KL}}(\mathbf P^{Z,\mathrm{ctrl}}\|\mathbf P^c)
&\le\tfrac12\mathbb E_{\mathbb P}\int_0^H\sum_{i\in I}\|u_i(t)\|^2dt,\\
\left(\mathbb E_{\mathbb P}\int_0^H\sum_{i\in I}\|u_i(t)\|^2dt\right)^{1/2}
&\le s_\sigma\sqrt{|I|}\,\Theta_q(\kappa H)\mathcal E_{J^c}.
\end{align*}
A disturbance starting in \(J^c\) needs at least \(q\) range-\(R\) influence hops to reach \(I\);
the Dyson expansion yields the second inequality. Data processing and Pinsker then give
\eqref{eq:buffered_stability_summary} \citep{gibbs2002probability}. Each window has its own
full-state hybrid, so overlapping
windows need not be closed or independent. The extended version proves the inequalities and an
exponentially localized variant. Its nearest-neighbor construction also shows factorial-order
continuous-time leakage, rather than an exact finite-speed cutoff.

\begin{corollary}[Path-TV drift-perturbation locality]
\label{cor:derived_quasilocality}
Under Theorem~\ref{thm:buffered_finite_propagation}, suppose the drifts agree on \(J\), so
\(\mathcal E_J=0\), and \(\mathcal E_{J^c}\le M\). For every measurable functional \(F\) of
the observed path with \(\|F\|_\infty\le1\),
\begin{equation}
|\mathbb E_bF-\mathbb E_{\widetilde b}F|
\le s_\sigma\sqrt{|I|}\,\Theta_q(\kappa H)M.
\label{eq:derived_quasilocality}
\end{equation}
The same modulus therefore controls endpoint bounded-Lipschitz distance. Thus finite-range
influence derives a factorially decaying operational analogue of the locality moduli used in
size-uniform weak comparisons \citep{xi2026local}. It is not a verification of the
exact-reverse-semigroup gradient assumption in that work: this statement concerns drift
perturbations in the stronger TV metric, uses a common initial law, and does not cover arbitrary
changes of initialization.
\end{corollary}
\begin{proof}
Set \(\mathcal E_J=0\) in \eqref{eq:buffered_stability_summary} and use
\(\sup_{\|F\|_\infty\le1}|\mathbb E_PF-\mathbb E_QF|=2\mathrm{TV}(P,Q)\). Endpoint projection
and restriction to bounded-Lipschitz tests are data-processing operations.
\end{proof}

\begin{theorem}[Buffered Euler comparison]
\label{thm:buffered_euler_main}
Let \(0=t_0<\cdots<t_N=H\), \(h_n=t_{n+1}-t_n\), and consider two Euler chains with a common
initial law and updates
\[
X_{n+1,i}=X_{n,i}+h_nb_{n,i}(X_n)+\sqrt{h_n}\,V_{n,i}^{1/2}\xi_{n+1,i},
\]
and analogously for \(\widetilde b_n\). In each chain the innovations are standard Gaussian and
independent over both time and blocks, and the deterministic \(V_{n,i}\succ0\) are common to both
chains. Suppose \(b_n\) has range
\(R\ge1\) and block influences satisfying
\begin{align*}
\|b_{n,i}(x)-b_{n,i}(y)\|&\le\sum_j a_{ij}^{(n)}\|x_j-y_j\|,\\
a_{ij}^{(n)}&=0\quad\text{if }|i-j|>R,\\
\max_{n,i}\sum_j a_{ij}^{(n)}&\le\kappa.
\end{align*}
Assume \(s_V:=\max_{n,i}\|V_{n,i}^{-1/2}\|_{\mathrm{op}}<\infty\).
For \(I\subset J\), set
\(q=\lceil d(I,J^c)/R\rceil\), \(\delta_n=b_n-\widetilde b_n\), and use the row hybrid
\(c_{n,i}=b_{n,i}\) on \(J\), \(c_{n,i}=\widetilde b_{n,i}\) on \(J^c\). In the corresponding
coalescing coupling,
\[
Z_{n+1,i}=Z_{n,i}+h_nc_{n,i}(Z_n)
+\sqrt{h_n}V_{n,i}^{1/2}(\xi_{n+1,i}+u_{n,i}),
\]
and the normalized innovation shift on \(I\) is
\[
u_{n,i}=\sqrt{h_n}V_{n,i}^{-1/2}
\{b_{n,i}(X_n)-c_{n,i}(Z_n)\}\mathbf1_{\{i\in I\}}.
\]
Let \(\mathbb P\) denote this coupling and define
\begin{align*}
\mathcal E_{J,\Pi}^2
&:=\sum_{n=0}^{N-1}h_n\mathbb E_{\widetilde b}
 \sum_{j\in J}\|V_{n,j}^{-1/2}\delta_{n,j}(\widetilde X_n)\|^2,\\
\mathcal E_{J^c,\Pi}^2
&:=\sum_{n=0}^{N-1}h_n\sup_{j\notin J}
 \mathbb E_{\mathbb P}\|\delta_{n,j}(Z_n)\|^2.
\end{align*}
If these and the control energy are finite, then the observed grid-path laws, hence their endpoint
marginals, obey
\begin{equation}
\mathrm{TV}(P_{I,\Pi}^b,P_{I,\Pi}^{\widetilde b})
\le\tfrac12\mathcal E_{J,\Pi}
+\tfrac12s_V\sqrt{|I|}\,
\Theta_{q,N}^{\mathrm{disc}}(\kappa H)\mathcal E_{J^c,\Pi},
\label{eq:buffered_euler_main}
\end{equation}
where \(\Theta_{q,N}^{\mathrm{disc}}(z):=\sum_{k=q}^{N-1}z^k/k!\le\Theta_q(z)\).
If \(J^c=\varnothing\), the exterior term is zero; in particular, its multiplier is exactly zero
when \(q\ge N\).
\end{theorem}

The finite-step cutoff is not a claim that a finite-range Euler sampler is globally local: it says
only that an exterior \emph{drift perturbation introduced during} an \(N\)-step explicit chain has
at most \(N-1\) propagation hops. In the row-hybrid/control proof, with bold symbols denoting full
grid-path laws,
\begin{align*}
D_{\mathrm{KL}}(\mathbf P_\Pi^{\widetilde b}\|\mathbf P_\Pi^c)&=\tfrac12\mathcal E_{J,\Pi}^2,\\
\left(\mathbb E_{\mathbb P}\sum_n\|u_n\|^2\right)^{1/2}
&\le s_V\sqrt{|I|}\,\Theta_{q,N}^{\mathrm{disc}}(\kappa H)
\mathcal E_{J^c,\Pi}.
\end{align*}
The second inequality expands the ordered products \(\prod_n(I+h_nA_n)\) and applies a discrete
Schur bound; full details are in the extended version.
For VP Euler, set \(H=1\) and put \(\vartheta_n=1-t_n\). The scheme-matched quantities are
\begin{align*}
V_{n,i}&=\left\{h_n^{-1}\int_{\vartheta_{n+1}}^{\vartheta_n}\beta(s)ds\right\}I,\\
\delta_n&=\beta(\vartheta_n)(\widehat s_{\vartheta_n}-s^\star_{\vartheta_n}).
\end{align*}
On the uniform grid with \(N=T\), the first coefficient is the original \(\bar\beta_{T-n}\).
Crucially, \(\mathcal E_{J,\Pi}\) is then measured under the reference exact-score Euler rollout,
not under \(q_{\vartheta_n}\). A denoising-law version still needs explicit rollout transfer.

The theorem cleanly locates the remaining end-to-end terms. If \(b^\star=b^{s^\star}\) is the
exact VP reverse drift and
\(D_{I,\Pi}^{\mathrm{exact}}:=
\mathrm{TV}((P_{\Pi,q_1}^{b^\star})_I,(q_0^{\mathrm{vid}})_I)\), then triangle inequality and
data processing give the implemented-sampler bound
\begin{align*}
&\mathrm{TV}((P_{\Pi,\pi_1}^{b})_I,(q_0^{\mathrm{vid}})_I)\\
&\quad\le \mathrm{TV}(\pi_1,q_1)+D_{I,\Pi}^{\mathrm{exact}}\\
&\qquad+\text{the right side of \eqref{eq:buffered_euler_main}},
\end{align*}
where the comparison on the right uses common initialization \(q_1\). The general theorem does not
make the first two terms local; the Gaussian result below controls their fixed-window effect by
direct covariance analysis.

\begin{corollary}[Training-law local comparison]
\label{cor:training_law_local}
Take \(H=1\), let \(\widetilde b\) be the exact VP reverse drift, and let \(b\) be a
finite-range learned reverse drift satisfying Theorem~\ref{thm:buffered_finite_propagation}, with
both processes initialized from \(q_1\).
For a buffer \(J\supset I\), write \(\delta=b-\widetilde b\) and define
\[
\epsilon_J^2:=\int_0^1\mathbb E_{q_{1-t}}
 \sum_{j\in J}\|\sigma_j(t)^{-1}\delta_j(t,X)\|^2dt.
\]
Let \(\mu_t=\mathcal L_{\mathbb P}(Z_t)\) be the controlled-hybrid marginal from the theorem,
\(p\in(1,\infty)\), and \(p'=p/(p-1)\). For \(T_{t,j}(x)=\delta_j(t,x)\), assume
\((T_{t,j})_{\#}\mu_t\ll (T_{t,j})_{\#}q_{1-t}\) for a.e.\ \(t\) and all \(j\notin J\), and set
\begin{align*}
\Lambda_p&:=\mathop{\mathrm{ess\,sup}}_{t,j\notin J}
\left\|\frac{d((T_{t,j})_{\#}\mu_t)}{d((T_{t,j})_{\#}q_{1-t})}
\right\|_{L^p((T_{t,j})_{\#}q_{1-t})},\\
\epsilon_{J^c,p}^2&:=\int_0^1\sup_{j\notin J}
\left(\mathbb E_{q_{1-t}}\|\delta_j(t,X)\|^{2p'}\right)^{1/p'}dt.
\end{align*}
Assume \(\Lambda_p<\infty\). Then, with \(q=\lceil d(I,J^c)/R\rceil\) and
\(P_{I,1}^b\) denoting the terminal observed marginal,
\begin{equation}
\mathrm{TV}\!\left(P_{I,1}^b,(q_0^{\mathrm{vid}})_I\right)
\le\tfrac12\epsilon_J+\tfrac12s_\sigma\sqrt{|I|}\,
\Theta_q(\kappa)\Lambda_p^{1/2}\epsilon_{J^c,p}.
\label{eq:training_law_local}
\end{equation}
\end{corollary}
Only the buffered term \(\epsilon_J\) is controlled by the ordinary denoising-score objective:
validation denoising samples estimate a surrogate differing from \(\epsilon_J^2\) by a
predictor-independent term, with the appropriate VP weighting
\citep{vincent2011denoising,ho2020ddpm}.
The exterior term replaces a state supremum by a forward-law \(2p'\)-moment, but also requires the
controlled-hybrid shift factor \(\Lambda_p\); for \(p=2\), its multiplier is the fourth root of one
plus the worst-case pushforward \(\chi^2\)-divergence. The controlled checks below estimate neither
factor for a real generator. Thus the corollary identifies the missing rollout-to-training
condition rather than certifying a model. For fixed window and hop geometry, the bound is uniform in clip length
only when these quantities, \(s_\sigma\), and \(\kappa\) are uniform in the center and \(L\).
A checkable sufficient condition is
\(\mu_t\ll q_{1-t}\) with
\(\operatorname*{ess\,sup}_t\|d\mu_t/dq_{1-t}\|_{L^p(q_{1-t})}\le B\): conditional Jensen then
gives \(\Lambda_p\le B\). This condition is not automatically dimension-free.

\paragraph{Uniform residuals.}
If the weighted training-law residual contributes at most \(\epsilon^2\) per block inside \(J\)
and \(\epsilon_{J^c,p}\le M\), then \eqref{eq:training_law_local} gives
\begin{equation}
\mathrm{TV}\!\left(P_{I,1}^b,(q_0^{\mathrm{vid}})_I\right)
\le\tfrac12\sqrt{|J|}\,\epsilon
+\tfrac12s_\sigma\sqrt{|I|}\,\Theta_q(\kappa)\Lambda_p^{1/2}M.
\label{eq:uniform_residual_specialization}
\end{equation}
Increasing the buffer raises the directly charged interior term but increases the minimum hop
count \(q\); it is useful only once the Poisson tail falls faster than the accumulated interior
error grows. Local TV controls every bounded statistic and event on the window, not only smooth
observables, but it says nothing about events whose support grows with the full clip.

\section{Gaussian Verification: Banded Precision to Local Laws}
The Gaussian setting gives a concrete structural result without assuming a neural architecture.
It also separates two statements that are easy to merge incorrectly: covariance structure can
prove a small score-truncation residual, but it does not by itself close a projected reverse
sampler. Consider, for example, a stable full-rank vector AR process
\(X^{(\ell)}=AX^{(\ell-1)}+\eta_\ell\), where \(\rho(A)<1\) and the innovation covariance is
positive definite. Its finite-video precision is block banded up to boundary blocks
\citep{lauritzen1996graphical}.

\begin{theorem}[Gaussian banded-precision locality]
\label{thm:gaussian_ar_temporal_locality}
\label{prop:gaussian_ar_score_decay}
Let \(q_0^{\mathrm{vid}}=N(0,\Sigma_0)\) be nondegenerate. Assume its temporal precision is block
banded with a fixed block bandwidth and satisfies
\(0<\lambda_-I\preceq\Sigma_0^{-1}\preceq\lambda_+I\), where \(\lambda_\pm\) are independent of
\(L\). Under VP noising, let
\begin{align*}
q_\tau^{\mathrm{vid}}&=N(0,\Sigma_\tau),\\
\Sigma_\tau&=a_\tau^2\Sigma_0+(1-a_\tau^2)I,\\
s_\tau^\star(x)&=-\Sigma_\tau^{-1}x.
\end{align*}
There are \(C<\infty\) and \(\rho\in(0,1)\), independent of \(L\), such that the precision
blocks satisfy
\[
\|\left(\Sigma_\tau^{-1}\right)_{\ell j}\|_{\mathrm{op}}
\le C\rho^{|\ell-j|}
\]
uniformly in \(\tau\). If \(\sup_{\tau,j}\mathbb E\|X_\tau^{(j)}\|^2\le M_2\), then
\begin{align}
\max_{1\le \ell\le L}
\mathbb E\|s_{\tau,\ell}^\star(X_\tau)
-s_{\tau,\ell}^{\star,(r)}(X_\tau)\|^2
&\le C'\rho^{2r}.
\label{eq:gaussian_tail_main}
\end{align}
Consequently \(\varepsilon_{\mathrm{tail}}^2(r)\le LC'\rho^{2r}\), while normalized
per-frame tail quantities remain stable in \(L\) for fixed \(r\).
\end{theorem}

\paragraph{Proof idea.}
Let \(Q_0=\Sigma_0^{-1}\). The noised precision is a rational matrix function of the fixed-bandwidth
SPD matrix \(Q_0\):
\[
Q_\tau=\Sigma_\tau^{-1}
=Q_0\{a_\tau^2I+(1-a_\tau^2)Q_0\}^{-1}.
\]
The spectral bounds are uniform over both \(L\) and \(\tau\). Inverse-decay theorems for banded
positive-definite matrices therefore give uniform geometric decay of the blocks of \(Q_\tau\)
\citep{demko1984decay,benzi2007decay}. Fixed bandwidth and separate upper and
lower spectral bounds matter here; a bounded condition number alone would allow the overall scale
to vary with \(L\).

For a fixed block \(\ell\), truncate the precision row:
\(\widetilde s_{\tau,\ell}^{(r)}(X_\tau)
=-\sum_{|j-\ell|\le r}(Q_\tau)_{\ell j}X_\tau^{(j)}\). Conditional expectation is the
\(L^2\)-optimal local predictor, so its error is no larger than the error of this explicit
truncation. Minkowski's inequality, rather than an independence assumption, yields
\begin{align*}
&\left(\mathbb E\left\|\sum_{|j-\ell|>r}
(Q_\tau)_{\ell j}X_\tau^{(j)}\right\|^2\right)^{1/2}\\
&\qquad\le\sum_{|j-\ell|>r}\|(Q_\tau)_{\ell j}\|_{\mathrm{op}}
(\mathbb E\|X_\tau^{(j)}\|^2)^{1/2}\\
&\qquad\le 2C\sqrt{M_2}\,\frac{\rho^{r+1}}{1-\rho}.
\end{align*}
Squaring and taking the maximum proves \eqref{eq:gaussian_tail_main} even though the omitted frames are
correlated. This establishes score locality but not yet the output law. In the same Gaussian class,
the missing stability step can be proved directly.

There is an important distinction between the two local score constructions used here. The
canonical predictor in \eqref{eq:r_local_score} is optimal for each target row separately, but
stacking these overlapping marginal scores need not produce a symmetric linear field or the
gradient of one joint Gaussian density. By contrast, the symmetric truncation
\(Q_\tau^{[R]}\) below defines one globally consistent coupled drift. Its explicit row-truncation
error upper-bounds the canonical predictor's error by conditional-expectation optimality. Thus the
next theorem verifies an oracle local operator with well-defined global dynamics; it does not
silently identify that operator with a learned stack of marginal-score projections.

\begin{theorem}[Coupled Gaussian local-sampler rate]
\label{thm:gaussian_local_sampler}
Under Theorem~\ref{thm:gaussian_ar_temporal_locality}, assume \(\beta\in C^1[0,1]\). Let
\(Q_\tau^{[R]}\) be the symmetric radius-\(R\) block truncation of \(Q_\tau=\Sigma_\tau^{-1}\),
and take \(R\) large enough that \(Q_\tau^{[R]}\succ0\) uniformly. Let \(P_T^{[R]}\) be the
radius-\(R\) reverse Euler sampler driven by \(-Q_\tau^{[R]}x\), initialized from \(N(0,I)\).
For every fixed observed radius \(w\), write \(m_w:=2w+1\) and
\(\Delta_{R,T}=a_1^2+\rho^R+T^{-1}\). Then
\begin{align}
\mathsf D_{\max}^{(w)}(P_T^{[R]},q_0^{\mathrm{vid}})
&\le \min\!\left\{1,C\sqrt{m_wd_f}\,\Delta_{R,T}\right\},
\label{eq:gaussian_local_sampler_rate}\\
\mathrm{TV}(P_T^{[R]},q_0^{\mathrm{vid}})
&\le \min\!\left\{1,C\sqrt{Ld_f}\,\Delta_{R,T}\right\}.
\label{eq:gaussian_full_sampler_rate}
\end{align}
The constant is independent of \(L,R,T\). Hence every fixed-radius window has a
length-uniform rate, and \(\mathsf D_{\mathrm{loc}}^{(w)}\le
\mathsf D_{\max}^{(w)}\). The corresponding full-joint upper bound retains a \(\sqrt L\)
factor, even though this upper bound alone does not assert that every instance attains that rate.
\end{theorem}

For a fixed noising horizon, \(a_1^2\) is a terminal-initialization floor. The displayed error tends
to zero only along schedules or horizons with \(a_1\to0\), together with \(R,T\to\infty\).

The proof uses the block row-sum norm. Precision decay gives
\(\sup_\tau\|Q_\tau-Q_\tau^{[R]}\|_{\mathrm{row}}\le C\rho^R\). Comparing the exact and
truncated reverse covariance equations, terminal initialization contributes \(O(a_1^2)\), drift
truncation contributes \(O(\rho^R)\), and the linear covariance recursion has Euler error
\(O(T^{-1})\), all uniformly in \(L\). Restricting to a window preserves this covariance bound;
Gaussian KL and Pinsker contribute only the square root of the window dimension. This verifies
stability rather than assuming it. Full details are in the extended version; related exact Gaussian
diffusion calculations appear in \citet{pierret2025gaussian}.

\section{Global TV as a Contrasting Baseline}
The local results do not improve the metric for free. To make the contrast precise, define
\begin{align}
\mathfrak I_{\mathrm{full}}(T)
&:=\mathrm{TV}(P_{T,\pi_1}(\widehat s),P_{T,q_1}(\widehat s)),
\label{eq:full_init_module}\\
\mathfrak E_{\mathrm{app}}^{\mathrm{full}}(r)
&:=\mathrm{TV}(P_{T,q_1}(\widehat s),P_{T,q_1}(s^{\star,(r)})),
\label{eq:full_app_module}\\
\mathfrak D_{\mathrm{full}}(r,T)
&:=\mathrm{TV}(P_{T,q_1}(s^{\star,(r)}),P_{\infty,q_1}(s^{\star,(r)})),
\label{eq:full_disc_module}\\
\Psi_{\infty,\mathrm{full}}(r)
&:=\mathrm{TV}(P_{\infty,q_1}(s^{\star,(r)}),P_{\infty,q_1}(s^\star)).
\label{eq:full_tail_inf_module}
\end{align}

\begin{proposition}[Global comparison scaffold]
\label{thm:vp_video_concrete}
Let \(P_T^{\mathrm{vid}}=P_{T,\pi_1}(\widehat s)\),
\(B_1=\int_0^1\beta(\tau)d\tau\), \(a_1=e^{-B_1/2}\), and suppose
\(\mathbb E\|X_0\|^2\le R_0^2\). Under Assumption~\ref{ass:score_regular},
\begin{align}
\mathrm{TV}(P_T^{\mathrm{vid}},q_0^{\mathrm{vid}})
&\le \mathfrak I_{\mathrm{full}}(T)+\mathfrak E_{\mathrm{app}}^{\mathrm{full}}(r)
+\mathfrak D_{\mathrm{full}}(r,T)\nonumber\\
&\quad+\Psi_{\infty,\mathrm{full}}(r),
\label{eq:vp_video_modular_full_exact}
\end{align}
and
\begin{equation}
\mathfrak I_{\mathrm{full}}(T)
\le\mathrm{TV}(\pi_1,q_1)
\lesssim a_1R_0+\sqrt{Ld_f}\,a_1^2.
\label{eq:vp_video_modular_full}
\end{equation}
\end{proposition}

The display is an accounting identity plus terminal-transfer bound, not the paper's locality
advance. Continuous score truncation can be charged under the exact forward marginals by
Girsanov. In contrast, the learned discrete chain evaluates its residual on its own rollout law;
replacing that expectation by the training-law quantity \(\varepsilon_{\mathrm{app}}(r)\) requires
the explicit sampler-law transfer condition given in the extended version. Euler control is likewise a
separate numerical module. Keeping these terms visible prevents forward-law score accuracy from
being mistaken for a complete sampler guarantee \citep{zhou2026stability}.

Full-joint length dependence already appears in simple product families. For products
\(P=\prod_{\ell=1}^LP_\ell\) and \(Q=\prod_{\ell=1}^LQ_\ell\), a constant one-frame KL \(\delta\)
gives \(D_{\mathrm{KL}}(P\|Q)=L\delta\); a constant one-frame squared Hellinger distance \(h^2>0\)
gives \(H^2(P,Q)=1-(1-h^2)^L\) and \(\mathrm{TV}(P,Q)\ge H^2(P,Q)\)
\citep{gibbs2002probability}. Thus homogeneous full-vector residuals naturally scale like
\(\sqrt L\), whereas Theorems~\ref{thm:buffered_finite_propagation}
and~\ref{thm:gaussian_local_sampler} can remain length-uniform for fixed windows only under their
stated uniformity conditions.

\section{Related Work}
Score diffusion grew from nonequilibrium chains, score matching, denoising estimation, and
reverse-time dynamics
\citep{sohldickstein2015deep,hyvarinen2005score,vincent2011denoising,song2019ncsn,
ho2020ddpm,song2021sde}. Fast solvers reduce numerical sampling cost \citep{lu2022dpmsolver};
global convergence analyses decompose initialization, score, and discretization error across
stochastic, DDPM-type, and ODE samplers
\citep{lee2022polynomial,benton2024dlinear,chen2023sampling,conforti2025kl,
li2024towards,li2024oddt}, including coupled SDEs for graphs \citep{su2025nonasymptotic}.
They do not distinguish fixed windows from full joint laws.

Closest to our setting, \citet{gottwald2025localized} use the same conditional score projection,
structured diffusion models use sparse attention \citep{weilbach2023graphically} or stochastic
block representations \citep{su2025sbgd}, and \citet{fu2025diffusiontransformer} study diffusion
transformers on spatiotemporal Gaussian processes, a structure-dependent learning problem with
analogues in excess-risk analysis for graph neural networks \citep{su2025interplay}.
Image-locality work analyzes patch behavior
\citep{kamb2025analytic,niedoba2025mechanistic}, its data-statistical origin
\citep{lukoianov2025locality}, and distribution-dependent phases \citep{hu2025phases}.
Most directly, \citet{xi2026local} prove size-uniform fixed-patch weak control from assumed dynamic
quasi-locality and on-rollout error. Our different scope is an exact VP obstruction, a local-TV
row-hybrid/control bound transferred toward the training law, and a discrete Gaussian AR theorem
that verifies length-uniform sampler stability.

Classical comparison and interacting-diffusion locality
\citep{dobrushin1970prescribing,oliveira2020interacting} motivate our propagation argument, while
initialization analysis \citep{fassina2026initialization} and banded inverse decay
\citep{demko1984decay,benzi2007decay} ground separate modules. Our additions
are the controlled-hybrid density-ratio term and the Euler innovation-KL cutoff. Video systems use
latent generation \citep{blattmann2023videoldm}, sparse or streaming long-horizon inference
\citep{harvey2022flexible,kim2024fifo}, and localized space--time attention
\citep{zhang2025sliding}; a survey reviews the associated consistency, duration, and cost challenges
\citep{melnik2024videodiffsurvey}. We identify probabilistic conditions for a local-law guarantee,
without claiming these systems satisfy them; the extended version gives a more comprehensive comparison.

\section{Conclusion and Limitations}
Temporal score structure does not make full-video TV length-free: local-law control also needs
propagation, rollout transfer, initialization, and discretization control. We prove the propagation
step in continuous and discrete time and verify an end-to-end rate in the banded-precision Gaussian
class. Spatial dimension remains hidden in frame-block constants, and fixed-window TV does not
certify clip-wide events, long-range semantics, perceptual quality, or prompt dependence. Extending
verified local-law guarantees beyond the Gaussian regime remains open.

\bibliography{reference}

\onecolumn
\raggedbottom
\appendix
\setcounter{secnumdepth}{2}
\counterwithin{theorem}{section}
\numberwithin{equation}{section}
\counterwithin{figure}{section}
\counterwithin{table}{section}

\section*{Technical Appendix}
\section{Proof Details for the Concrete VP Analysis}
\label{app:vp_proofs}

This appendix expands the proof of Proposition~\ref{thm:vp_video_concrete} and
Theorems~\ref{thm:buffered_finite_propagation}, 
\ref{thm:gaussian_ar_temporal_locality}, and \ref{thm:gaussian_local_sampler}. We write
\(P_{\nu_1}^\sigma\) for the path law of the reverse SDE driven by a score field \(\sigma_\tau\)
and initialized from terminal law \(\nu_1\), and \(P_{\infty,\nu_1}(\sigma)\) for its generated law
at time \(0\). The notation \(P_{T,\nu_1}(\sigma)\) denotes the corresponding Euler sampler.

\paragraph{Proof roadmap.}
The appendix follows the same hierarchy as the main text. Lemma~\ref{lem:vp_terminal_prior}
controls full-law terminal-prior mismatch. Lemma~\ref{lem:girsanov_score}
gives the standard full-path perturbation bound, while Lemmas~\ref{lem:full_path_projection}
and~\ref{lem:closed_window_girsanov} clarify what is and is not justified after projection.
Projected local-window TV can always be bounded by a full-path residual; charging only a buffer
requires additional dynamics. Theorem~\ref{thm:buffered_finite_propagation} supplies that missing
step for coupled finite-range drifts without treating overlapping windows as closed subsystems.
Theorem~\ref{thm:buffered_euler_supp} proves the scheme-matched Gaussian-innovation analogue and
its finite-step cone. Theorem~\ref{thm:gaussian_local_sampler} instead proves length-uniform local
convergence by direct covariance comparison.

\subsection{Primitive Sufficient Conditions and Proof Ingredients}

\subsubsection{Sufficient-condition modules}
\label{app:modules}

The main text avoids presenting the following requirements as primitive assumptions. They are
replaceable sufficient-condition modules used only when one wants explicit rates rather than the
bare decompositions.

\begin{assumption}[Module T: conditional residual tail]
\label{ass:conditional_tail}
Under Assumption~\ref{ass:temporal_structure}(ii), the conditional residuals outside a radius-\(r\)
window satisfy, for every \(\tau\) and \(\ell\),
\[
\left(
\mathbb E
\left\|
s_{\tau,\ell}^\star(X_\tau)
-
s_{\tau,\ell}^{\star,(r)}(X_{\tau,\ell-r:\ell+r})
\right\|^2
\right)^{1/2}
\le
C_{\mathrm{tail}}\frac{\rho^{r+1}}{1-\rho}.
\]
This is stronger than pointwise score decay alone. It is used to instantiate temporal-tail terms,
not to prove the full-TV decomposition.
\end{assumption}

\begin{assumption}[Module E: localized VP Euler drift regularity]
\label{ass:vp_local_regular}
Fix a radius \(r\), and let
\[
b_{\tau,\ell}^{(r)}(x)
:=
\frac12\beta(\tau)x^{(\ell)}
+\beta(\tau)s_{\tau,\ell}^{\star,(r)}(x_{I_\ell^{(r)}})
\]
be the exact localized reverse drift for frame \(\ell\). For any nonuniform partition
\(\Pi=\{0=\tau_0<\cdots<\tau_T=1\}\), write
\[
h_n:=\tau_n-\tau_{n-1},\qquad
\bar\beta_n:=h_n^{-1}\int_{\tau_{n-1}}^{\tau_n}\beta(u)\,du,
\]
and let \(\bar Y^\Pi\) be the continuous Euler interpolation with frozen drift
\(b_{\tau_n}^{(r)}(\bar Y^\Pi_{\tau_n})\) and diffusion coefficient
\(\sqrt{\beta(\tau)}I\) on the interval \([\tau_{n-1},\tau_n]\). All interpolation and filtration
statements are parameterized by increasing reverse time \(u=1-\tau\); hence
\(\bar Y^\Pi_{\tau_n}\) is the current adapted endpoint, not a future value. We retain \(\tau\)
only to match the forward-noising notation. There are constants
\(\Gamma_r\ge1\) and \(k_{\mathrm{EM}}(r)\ge1\), independent of \(L\) and \(T\), such that the
following numerical-analysis conditions hold uniformly over partitions.
\begin{enumerate}
    \item The localized reverse SDE and the Euler interpolations are well posed and satisfy the
    square-integrability requirements in Assumption~\ref{ass:score_regular}. For every comparison
    used below, the stochastic exponential for the Euler drift replacement is a true martingale
    (for example, its Novikov condition holds).
    \item The localized drift increments along the Euler interpolation satisfy, for
    \(t\in[\tau_{n-1},\tau_n]\),
    \begin{align}
    \sum_{\ell=1}^L
    \mathbb E
    \left\|
    b_{t,\ell}^{(r)}(\bar Y^\Pi_t)
    -
    b_{\tau_n,\ell}^{(r)}(\bar Y^\Pi_{\tau_n})
    \right\|^2
    &\le
    \Gamma_r L
    \left[
    k_{\mathrm{EM}}(r)(\tau_n-t)+h_n^2
    \right],
    \label{eq:clean_em_full_increment}\\
    \frac1L\sum_{a=1}^L
    \mathbb E
    \sum_{\ell\in I_a^{(r)}}
    \left\|
    b_{t,\ell}^{(r)}(\bar Y^\Pi_t)
    -
    b_{\tau_n,\ell}^{(r)}(\bar Y^\Pi_{\tau_n})
    \right\|^2
    &\le
    \Gamma_r
    \left[
    k_{\mathrm{EM}}(r)(\tau_n-t)+h_n^2
    \right].
    \label{eq:clean_em_local_increment}
    \end{align}
 \end{enumerate}
The quantity \(k_{\mathrm{EM}}(r)\) is a local Euler dimension, not a score-class entropy. For
ambient VP noise one may take \(k_{\mathrm{EM}}(r)\lesssim m_r^2d_f\) under bounded local drift.
Replacing \(d_f\) by an intrinsic \(k_f\) in this term requires a latent or projected diffusion, or
another local quadratic-variation argument.
\end{assumption}

\begin{assumption}[Module S: sampler-path score transfer]
\label{ass:sampler_score_transfer}
For each approximation or tail residual functional \(\zeta_\tau(x)\) used to instantiate a discrete
comparison, the relevant \(q_1\)-initialized Euler comparison chain \(Y_n\) satisfies
\[
\left|
\sum_{n=1}^T h_n\,\mathbb E\zeta_{\tau_n}(Y_n)
-
\int_0^1\mathbb E_{X_\tau\sim q_\tau^{\mathrm{vid}}}\zeta_\tau(X_\tau)\,d\tau
\right|
\le
\mathfrak T_{\zeta}(r,T).
\]
No rate is hidden in this definition: the relevant \(\mathfrak T_\zeta\) is retained explicitly
unless a model-specific weak-error theorem supplies its order. For a buffered local residual, a
length-free remainder additionally requires propagation control such as
Theorem~\ref{thm:buffered_finite_propagation}.
For the learned-to-local comparison in Theorem~\ref{thm:vp_video_concrete}, we orient the
transition KL from the chain driven by \(s^{\star,(r)}\) to the chain driven by \(\hat s\);
thus \(Y_n\) is the \(q_1\)-initialized localized-oracle Euler chain and
\(\mathfrak T_\zeta=\mathfrak T_{\mathrm{app}}(r,T)\).
\end{assumption}

A Lipschitz test functional together with
\(W_2(\mathcal L(Y_n),q_{\tau_n}^{\mathrm{vid}})=O(\sqrt{h_{\max}})\) yields only
\(\mathfrak T_\zeta=O(\sqrt{h_{\max}})\); after Pinsker this must not be reported as an
\(O(\sqrt{h_{\max}})\) TV term: it contributes only
\(O(h_{\max}^{1/4})\) through \(\sqrt{\mathfrak T_\zeta}\). Absorbing transfer at the Euler order requires, for example, a
first-order weak-error estimate for sufficiently smooth \(\zeta\). The linear-Gaussian theorem in
the main paper avoids this issue by comparing covariance recursions directly. The next proposition
gives one classical sufficient condition for the exact-score instance of Module S; its constant is
not claimed to be dimension-free.

\begin{proposition}[Primitive first-order weak transfer]
\label{prop:primitive_weak_transfer}
Consider the \(q_1\)-initialized Euler chain driven by the exact reverse score on a partition
\(\Pi\). Suppose its reverse drift and diffusion coefficient are globally Lipschitz, are \(C^4\)
in space and \(C^1\) in time, and their derivatives through the orders used in the weak It\^o
expansion have polynomial growth. Let \(\zeta_t(x)\) be \(C^4\) in space and \(C^1\) in time with
derivatives of polynomial growth. If the exact and Euler processes have uniform moments of a
sufficiently high order, then
\begin{equation}
\mathfrak T_\zeta(r,T)\le C_\zeta h_{\max}.
\label{eq:primitive_weak_transfer}
\end{equation}
Here \(C_\zeta\) may depend on the ambient dimension and on the derivative and moment bounds, but
not on the mesh size. Consequently this transfer contributes
\(O(h_{\max}^{1/2})\) after the square root in the TV bound.
\end{proposition}

\begin{proof}
The standard order-one weak Euler estimate gives, at every grid time,
\[
\left|\mathbb E\zeta_{\tau_n}(Y_n)
-\mathbb E_{q_{\tau_n}^{\mathrm{vid}}}\zeta_{\tau_n}(X)\right|
\le C_\zeta h_{\max};
\]
the time-dependent version follows by adjoining time as a state coordinate
\citep{kloeden1992numerical}. Multiplication by \(h_n\) and summation preserves this order because
\(\sum_n h_n=1\). The same regularity makes
\(t\mapsto\mathbb E_{q_t^{\mathrm{vid}}}\zeta_t(X)\) continuously differentiable with a bounded
derivative, so the endpoint quadrature error is also \(O(h_{\max})\). The triangle inequality gives
\eqref{eq:primitive_weak_transfer}.
\end{proof}

For the learned-to-local remainder \(\mathfrak T_{\mathrm{app}}(r,T)\), the comparison chain is
instead driven by \(s^{\star,(r)}\). Adding and subtracting its continuous-time marginal separates
ordinary Euler weak error from the covariate shift between the localized reverse law and
\(q_\tau^{\mathrm{vid}}\). The proposition above controls the former under analogous smoothness,
but the latter need not vanish as \(T\to\infty\). It therefore remains explicit unless a
model-specific change-of-measure or stability argument controls it.

The following proposition gives a primitive condition for Module E.

\begin{proposition}[Primitive conditions for the localized Euler increment bound]
\label{prop:primitive_em_increment}
Fix \(r\) and suppose the localized drift is blockwise Lipschitz in space and regular in time:
for all relevant \(t,s,x,y,\ell\),
\[
\left\|
b_{t,\ell}^{(r)}(x)-b_{s,\ell}^{(r)}(y)
\right\|
\le
D_r|t-s|+L_r\|x_{I_\ell^{(r)}}-y_{I_\ell^{(r)}}\|.
\]
Assume also the uniform moment bound
\(\sup_{n,j}\mathbb E\|b_{\tau_n,j}^{(r)}(\bar Y^\Pi_{\tau_n})\|^2\le B_r^2\), and that the VP
schedule is bounded above by \(\beta_{\max}\). Then the drift-increment displays
\eqref{eq:clean_em_full_increment}--\eqref{eq:clean_em_local_increment} hold with
\[
k_{\mathrm{EM}}(r)\asymp m_r^2d_f
\]
and with \(\Gamma_r\) depending polynomially on
\(1+B_r+D_r+L_r+\beta_{\max}\), but not on \(L\) or \(T\).
\end{proposition}

\begin{proof}
For \(t\in[\tau_{n-1},\tau_n]\), the continuous Euler interpolation satisfies
\[
\bar Y^\Pi_t-\bar Y^\Pi_{\tau_n}
=
-\int_t^{\tau_n} b_{\tau_n}^{(r)}(\bar Y^\Pi_{\tau_n})\,du
-\int_t^{\tau_n}\sqrt{\beta(u)}\,dW_u
\]
up to the harmless sign convention induced by running reverse time from \(\tau_n\) to
\(\tau_{n-1}\). Jensen's inequality and the stated moment bound make the deterministic part's
per-frame second moment at most \(B_r^2(\tau_n-t)^2\), and the Brownian increment has covariance
\((\int_t^{\tau_n}\beta(u)\,du)I_{d_f}\preceq \beta_{\max}(\tau_n-t)I_{d_f}\). By the elementary
inequality \(\|a+b\|^2\le2\|a\|^2+2\|b\|^2\) and Itô isometry, for every frame \(j\),
\[
\mathbb E
\|\bar Y^{\Pi,(j)}_t-\bar Y^{\Pi,(j)}_{\tau_n}\|^2
\le
C B_r^2h_n^2+C\beta_{\max}d_f(\tau_n-t).
\]
Summing this display over the at most \(m_r\) frames in a local block gives
\[
\mathbb E
\|\bar Y^\Pi_{t,I_\ell^{(r)}}-\bar Y^\Pi_{\tau_n,I_\ell^{(r)}}\|^2
\le
C m_rB_r^2 h_n^2+C\beta_{\max}m_rd_f(\tau_n-t).
\]
The blockwise drift regularity now gives, for every frame \(\ell\),
\[
\begin{aligned}
\mathbb E
\|b_{t,\ell}^{(r)}(\bar Y^\Pi_t)
-b_{\tau_n,\ell}^{(r)}(\bar Y^\Pi_{\tau_n})\|^2
&\le
C D_r^2h_n^2
+C L_r^2
\mathbb E
\|\bar Y^\Pi_{t,I_\ell^{(r)}}-\bar Y^\Pi_{\tau_n,I_\ell^{(r)}}\|^2\\
&\le
C(D_r^2+m_rL_r^2B_r^2)h_n^2
+C L_r^2\beta_{\max}m_rd_f(\tau_n-t).
\end{aligned}
\]
Summing this display over \(\ell\) proves the full-vector increment bound with
\(k_{\mathrm{EM}}(r)\gtrsim m_rd_f\), after absorbing the bounded coefficients into
\(\Gamma_r\). For the local-window average, write
\[
\frac1L\sum_{a=1}^L\sum_{\ell\in I_a^{(r)}} A_\ell
=
\frac1L\sum_{\ell=1}^L A_\ell\,
\#\{a:\ell\in I_a^{(r)}\}
\le
\frac{m_r}{L}\sum_{\ell=1}^L A_\ell,
\]
where \(A_\ell\) denotes the preceding framewise drift-increment square. This extra combinatorial
factor accounts for the fact that one frame belongs to up to \(m_r\) projected windows. Taking
\(k_{\mathrm{EM}}(r)\asymp m_r^2d_f\) gives a common statement that simultaneously covers the
full-vector and local-window increment bounds. Enlarging \(\Gamma_r\) to include polynomial
dependence on \(1+B_r+D_r+L_r+\beta_{\max}\) proves
\eqref{eq:clean_em_full_increment} and \eqref{eq:clean_em_local_increment}.
\end{proof}

\begin{lemma}[Exact reverse recovery]
\label{lem:exact_reverse_recovery}
For the VP forward process \eqref{eq:vp_forward_main}, the continuous reverse SDE driven by the
true score \(s_\tau^\star=\nabla\log q_\tau^{\mathrm{vid}}\) has marginal law
\(q_\tau^{\mathrm{vid}}\) at every reverse time. In particular,
\[
P_{\infty,q_1^{\mathrm{vid}}}(s^\star)=q_0^{\mathrm{vid}}.
\]
\end{lemma}

\begin{proof}
Under Assumption~\ref{ass:score_regular}, this is the standard time-reversal identity for nondegenerate diffusions
\citep{anderson1982reverse,haussmann1986time}. The forward process has
drift \(f(\tau,x)=-\frac12\beta(\tau)x\) and diffusion coefficient
\(g(\tau)=\sqrt{\beta(\tau)}\). The reverse-time drift is
\[
f(\tau,x)-g(\tau)^2\nabla\log q_\tau^{\mathrm{vid}}(x)
=
-\frac12\beta(\tau)x-\beta(\tau)s_\tau^\star(x)
\]
in forward-time orientation, equivalently
\(\frac12\beta(\tau)x+\beta(\tau)s_\tau^\star(x)\) after reparameterizing the dynamics from
\(\tau=1\) down to \(\tau=0\). Equivalently, if \(Y_u=X_{1-u}\), then \(Y_u\) solves an SDE whose
drift at original diffusion time \(\tau=1-u\) is
\(\frac12\beta(\tau)y+\beta(\tau)s_\tau^\star(y)\). The Fokker--Planck equation for this
time-reversed SDE is exactly the forward Fokker--Planck equation run backward on every
\([\epsilon,1]\), with terminal condition \(Y_0\sim q_1^{\mathrm{vid}}\). Hence the marginal of
the reverse process at every original time \(\tau>0\) is \(q_\tau^{\mathrm{vid}}\). Taking
\(\epsilon\downarrow0\) in the TV extension stipulated by Assumption~\ref{ass:score_regular}
gives the endpoint law \(q_0^{\mathrm{vid}}\).
\end{proof}

\begin{lemma}[VP terminal prior mismatch]
\label{lem:vp_terminal_prior}
Let \(X_1=a_1X_0+\sigma_1Z\), where \(Z\sim N(0,I_{d_v})\) is independent of \(X_0\),
\(\sigma_1^2=1-a_1^2\), and \(\mathbb E\|X_0\|^2\le R_0^2\). If
\(\pi_1=N(0,I_{d_v})\) and \(q_1^{\mathrm{vid}}\) is the law of \(X_1\), then
\[
\mathrm{TV}(q_1^{\mathrm{vid}},\pi_1)
\lesssim
a_1R_0+\sqrt{d_v}\,a_1^2 .
\]
\end{lemma}

\begin{proof}
Let \(\bar\pi_1=N(0,\sigma_1^2I_{d_v})\). We split the comparison into a random mean shift and a
deterministic covariance correction:
\[
\mathrm{TV}(q_1^{\mathrm{vid}},\pi_1)
\le
\mathrm{TV}(q_1^{\mathrm{vid}},\bar\pi_1)
+\mathrm{TV}(\bar\pi_1,\pi_1).
\]
For the first term, condition on \(X_0\). Since \(q_1^{\mathrm{vid}}\) is the mixture of
Gaussians \(N(a_1X_0,\sigma_1^2I_{d_v})\), convexity of total variation in its first argument gives
\[
\mathrm{TV}(q_1^{\mathrm{vid}},\bar\pi_1)
\le
\mathbb E_{X_0}
\mathrm{TV}\!\left(N(a_1X_0,\sigma_1^2I_{d_v}),N(0,\sigma_1^2I_{d_v})\right).
\]
For a fixed \(x\), the Gaussian mean-shift KL is
\[
\mathrm{KL}\!\left(N(a_1x,\sigma_1^2I_{d_v})\,\middle\|\,N(0,\sigma_1^2I_{d_v})\right)
=
\frac{a_1^2\|x\|^2}{2\sigma_1^2}.
\]
Pinsker's inequality therefore gives
\[
\mathrm{TV}(q_1^{\mathrm{vid}},\bar\pi_1)
\le
\mathbb E\frac{a_1\|X_0\|}{\sqrt{2}\sigma_1}
\lesssim
a_1R_0,
\]
where the final \(\lesssim\) hides the harmless constant in the nontrivial terminal-noise regime;
if \(a_1^2>1/2\), the claimed bound is immediate after increasing the universal constant because
\(\mathrm{TV}\le1\) and \(\sqrt{d_v}a_1^2\gtrsim1\). It remains to compare the centered Gaussians. For
\(a_1^2\le1/2\),
\[
\mathrm{KL}\!\left(N(0,\sigma_1^2I_{d_v})\,\middle\|\,N(0,I_{d_v})\right)
=
\frac{d_v}{2}\left(\sigma_1^2-1-\log\sigma_1^2\right)
\]
with \(\sigma_1^2=1-a_1^2\). The elementary inequality
\(-u-\log(1-u)\le C u^2\) for \(0\le u\le1/2\), applied with \(u=a_1^2\), yields
\[
\mathrm{KL}\!\left(N(0,\sigma_1^2I_{d_v})\,\middle\|\,N(0,I_{d_v})\right)
\lesssim
d_v a_1^4.
\]
Pinsker's inequality gives
\(\mathrm{TV}(\bar\pi_1,\pi_1)\lesssim\sqrt{d_v}\,a_1^2\). The triangle inequality completes
the proof.
\end{proof}

\begin{lemma}[Girsanov score perturbation]
\label{lem:girsanov_score}
Let \(\sigma_\tau\) and \(\tilde\sigma_\tau\) be two progressively measurable score fields
satisfying the square-integrability condition required by Girsanov's theorem. Let \(P^\sigma\)
and \(P^{\tilde\sigma}\) be the corresponding reverse-SDE path laws with the same terminal
initialization \(\nu_1\). Then
\begin{equation}
\mathrm{KL}\!\left(P^\sigma\middle\|P^{\tilde\sigma}\right)
\le
\frac{\beta_{\max}}{2}
\int_0^1
\mathbb E_{P^\sigma_\tau}
\|\sigma_\tau(Y_\tau)-\tilde\sigma_\tau(Y_\tau)\|^2\,d\tau .
\label{eq:girsanov_score_bound}
\end{equation}
Consequently,
\begin{equation}
\mathrm{TV}\!\left(P_{\infty,\nu_1}(\sigma),P_{\infty,\nu_1}(\tilde\sigma)\right)
\le
\left(\frac{\beta_{\max}}{4}
\int_0^1
\mathbb E_{P^\sigma_\tau}
\|\sigma_\tau(Y_\tau)-\tilde\sigma_\tau(Y_\tau)\|^2\,d\tau
\right)^{1/2}.
\label{eq:pinsker_score_bound}
\end{equation}
\end{lemma}

\begin{proof}
The two reverse SDEs have the same diffusion coefficient \(\sqrt{\beta(\tau)}I\) and drifts that
differ by \(\beta(\tau)(\sigma_\tau-\tilde\sigma_\tau)\). Girsanov's theorem
\citep{oksendal2003sde,liptser2001statistics} gives
\[
u_\tau(Y_\tau)
:=
\frac{\beta(\tau)(\sigma_\tau(Y_\tau)-\tilde\sigma_\tau(Y_\tau))}{\sqrt{\beta(\tau)}}
=
\sqrt{\beta(\tau)}(\sigma_\tau(Y_\tau)-\tilde\sigma_\tau(Y_\tau))
\]
as the Cameron--Martin control that changes the drift of the \(\tilde\sigma\)-reverse SDE into
the drift of the \(\sigma\)-reverse SDE. Under the square-integrability/Novikov condition included
in Assumption~\ref{ass:score_regular}, the path-space relative entropy is
\[
\mathrm{KL}(P^\sigma\|P^{\tilde\sigma})
=
\frac12
\int_0^1
\mathbb E_{P^\sigma_\tau}
\left\|
\sqrt{\beta(\tau)}
\bigl(\sigma_\tau(Y_\tau)-\tilde\sigma_\tau(Y_\tau)\bigr)
\right\|^2d\tau,
\]
which is bounded by \eqref{eq:girsanov_score_bound}. The terminal-law TV bound follows by data
processing from paths to terminal samples, followed by Pinsker's inequality
\(\mathrm{TV}(P,Q)\le\sqrt{\mathrm{KL}(P\|Q)/2}\) \citep{gibbs2002probability}.
\end{proof}

\begin{lemma}[Projection after full-path Girsanov]
\label{lem:full_path_projection}
Under the conditions of Lemma~\ref{lem:girsanov_score}, let \(I\subseteq[L]\) be a set of frame
indices and let \(P_{\infty,\nu_1,I}(\sigma)\) denote the generated marginal law on those
coordinates, with the same terminal initialization \(\nu_1\) for both processes. Then
\begin{equation}
\begin{aligned}
\mathrm{TV}\!\left(P_{\infty,\nu_1,I}(\sigma),P_{\infty,\nu_1,I}(\tilde\sigma)\right)
&\le
\mathrm{TV}\!\left(P_{\infty,\nu_1}(\sigma),P_{\infty,\nu_1}(\tilde\sigma)\right)
\\
&\le
\left(
\frac{\beta_{\max}}{4}
\int_0^1
\mathbb E_{P_{\nu_1,\tau}^\sigma}
\|\sigma_{\tau}(Y_\tau)-\tilde\sigma_{\tau}(Y_\tau)\|^2\,d\tau
\right)^{1/2}.
\end{aligned}
\label{eq:full_path_projection}
\end{equation}
This always-valid projected bound charges the full score residual, not only the coordinates in
\(I\).
\end{lemma}

\begin{proof}
The first inequality is data processing under the coordinate projection. The second is
Lemma~\ref{lem:girsanov_score} followed by data processing from paths to terminal samples and
Pinsker's inequality.
\end{proof}

\begin{lemma}[Closed-window Girsanov bound]
\label{lem:closed_window_girsanov}
Let \(J\subseteq[L]\) be a set of frame indices. Suppose that, under both score fields
\(\sigma\) and \(\tilde\sigma\), the reverse dynamics on \(J\) are closed: the drift coordinates in
\(J\) are measurable functions of \(Y_J\) only, and the Brownian coordinates on \(J\) are
independent of the Brownian coordinates outside \(J\). If the two processes have the same terminal
law on \(J\), then for any \(I\subseteq J\),
\begin{equation}
\mathrm{TV}\!\left(P_{\infty,I}(\sigma),P_{\infty,I}(\tilde\sigma)\right)
\le
\left(
\frac{\beta_{\max}}{4}
\int_0^1
\mathbb E
\sum_{j\in J}
\|\sigma_{\tau,j}(Y_{\tau,J})-\tilde\sigma_{\tau,j}(Y_{\tau,J})\|^2\,d\tau
\right)^{1/2}.
\label{eq:closed_window_girsanov}
\end{equation}
\end{lemma}

\begin{proof}
Under the closure assumption, \(Y_J\) is itself a nondegenerate diffusion with diffusion
coefficient \(\sqrt{\beta(\tau)}I_J\) and drift determined only by \(Y_J\). Applying the ordinary
Girsanov theorem to this lower-dimensional diffusion gives the path-space KL with the
coordinate-\(J\) drift difference. Data processing from the \(J\)-path to the terminal coordinates
in \(I\), followed by Pinsker's inequality, gives the display.
\end{proof}

\begin{lemma}[Discrete Gaussian transition perturbation]
\label{lem:discrete_score_perturbation}
Let \(P_{T,q_1}(\sigma)\) and \(P_{T,q_1}(\tilde\sigma)\) be the generated terminal laws of the Euler sampler
\eqref{eq:vp_euler_sampler} driven by score fields \(\sigma\) and \(\tilde\sigma\) from the same
true terminal initialization \(q_1\). Assume the discrete-to-continuous transfer condition in
Module S applies to the squared residual along the chain driven by \(\sigma\). Then
\begin{equation}
\mathrm{TV}\!\left(P_{T,q_1}(\sigma),P_{T,q_1}(\tilde\sigma)\right)
\le
C_\beta
\left(
\int_0^1\mathbb E_{q_\tau}
\|\sigma_\tau(X_\tau)-\tilde\sigma_\tau(X_\tau)\|^2d\tau
+\mathfrak T_\zeta(r,T)
\right)^{1/2}
\label{eq:discrete_score_perturbation}
\end{equation}
For \((\sigma,\tilde\sigma)=(s^{\star,(r)},\hat s)\), the right-hand side is at most
\(C_\beta(\varepsilon_{\mathrm{app}}(r)+\sqrt{\mathfrak T_{\mathrm{app}}(r,T)})\). For a projected
marginal, data processing gives the same bound with the full residual. A bound that charges only a
local or buffered residual requires
Lemma~\ref{lem:closed_window_girsanov} or
Theorem~\ref{thm:buffered_finite_propagation}.
\end{lemma}

\begin{proof}
Conditioned on \(Y_n=y\), the two Euler transitions are Gaussians with the same covariance
\(\bar\beta_n hI\), where
\(\bar\beta_n=h^{-1}\int_{\tau_{n-1}}^{\tau_n}\beta(u)\,du\), and means that differ by
\[
h\beta(\tau_n)\bigl(\sigma_{\tau_n}(y)-\tilde\sigma_{\tau_n}(y)\bigr).
\]
For Gaussians with common covariance \(\Sigma\), the transition KL is
\(\frac12\|\Delta\mu\|_{\Sigma^{-1}}^2\). Here \(\Sigma=\bar\beta_nhI\), so
\[
\mathrm{KL}\!\left(
K_n^\sigma(\cdot|y)\,\middle\|\,K_n^{\tilde\sigma}(\cdot|y)
\right)
=
\frac{h\beta(\tau_n)^2}{2\bar\beta_n}
\|\sigma_{\tau_n}(y)-\tilde\sigma_{\tau_n}(y)\|^2.
\]
Because \(\beta_{\min}\le \bar\beta_n\le \beta_{\max}\), this is bounded by
\[
C_\beta h
\|\sigma_{\tau_n}(y)-\tilde\sigma_{\tau_n}(y)\|^2.
\]
Let \(\mathbf P_{T,q_1}(\sigma)\) and \(\mathbf P_{T,q_1}(\tilde\sigma)\) denote the corresponding
Euler path laws. The chain rule for KL over Markov kernels gives
\[
\mathrm{KL}\!\left(\mathbf P_{T,q_1}(\sigma)\middle\|\mathbf P_{T,q_1}(\tilde\sigma)\right)
\le
C_\beta\sum_{n=1}^T h\,
\mathbb E_{\mathbf P_{T,q_1}(\sigma)}
\|\sigma_{\tau_n}(Y_n)-\tilde\sigma_{\tau_n}(Y_n)\|^2.
\]
Data processing to the generated endpoint and Pinsker's inequality
\citep{gibbs2002probability}, followed by Module S, upper-bound the Riemann sum by the
corresponding noising-path integral plus its explicit nonnegative transfer remainder; this gives
\eqref{eq:discrete_score_perturbation}.
For projected local windows, the same full-chain KL bound remains valid after projection by data
processing. The discarded coordinate-residual calculation is not used: hidden-coordinate drift
errors may alter the observed window through the state dependence of the dynamics.
\end{proof}

\begin{lemma}[Localized score replacement]
\label{lem:localized_replacement}
The continuous reverse laws driven by \(s^\star\) and \(s^{\star,(r)}\) satisfy
\begin{equation}
\mathrm{TV}\!\left(P_{\infty,q_1}(s^\star),P_{\infty,q_1}(s^{\star,(r)})\right)
\le
C_\beta\,\varepsilon_{\mathrm{tail}}(r).
\label{eq:localized_replacement}
\end{equation}
For completeness, the unused direct learned-to-exact comparison is
\begin{equation}
\mathrm{TV}\!\left(P_{\infty,q_1}(s^\star),P_{\infty,q_1}(\hat s)\right)
\le
C_\beta\,\varepsilon_{\mathrm{score}}.
\label{eq:learned_score_replacement}
\end{equation}
For normalized local-window discrepancies, data processing gives the same full-residual upper
bound. Replacing \(\varepsilon_{\mathrm{tail}}\) or \(\varepsilon_{\mathrm{score}}\) by buffered
local residuals requires Lemma~\ref{lem:closed_window_girsanov} or
Theorem~\ref{thm:buffered_finite_propagation}.
\end{lemma}

\begin{proof}
Apply Lemma~\ref{lem:girsanov_score} with
\((\sigma,\tilde\sigma)=(s^\star,s^{\star,(r)})\) and with
\((\sigma,\tilde\sigma)=(s^\star,\hat s)\). Under the exact reverse process driven by
\(s^\star\), the time-\(\tau\) law is \(q_\tau^{\mathrm{vid}}\) by
Lemma~\ref{lem:exact_reverse_recovery}. The two integrals are therefore exactly
\(\varepsilon_{\mathrm{tail}}^2(r)\) and \(\varepsilon_{\mathrm{score}}^2\), up to the VP schedule
constant.
For local-window marginals, Lemma~\ref{lem:full_path_projection} gives only the corresponding
full-residual bound in general. The paper therefore derives residual-on-buffer bounds from a
separate propagation argument rather than treating them as a consequence of projection.
\end{proof}

\begin{lemma}[Temporal tail bounds]
\label{lem:temporal_tail_bounds}
Under Module T,
\[
\mathcal R_{\mathrm{tail}}(r)
\le
C_{\mathrm{tail}}\frac{\rho^{r+1}}{1-\rho},
\qquad
\mathcal W_{\mathrm{tail}}^{(r)}
\le
\sqrt{m_r}\,C_{\mathrm{tail}}\frac{\rho^{r+1}}{1-\rho},
\qquad
\varepsilon_{\mathrm{tail}}(r)
\le
\sqrt L\,C_{\mathrm{tail}}\frac{\rho^{r+1}}{1-\rho}.
\]
\end{lemma}

\begin{proof}
The first inequality is immediate after averaging the per-frame bound in
Module T over \(\ell\) and integrating over \(\tau\). For a fixed
local window \(I_a^{(r)}\), the same assumption gives
\[
\left(
\int_0^1
\mathbb E
\sum_{j\in I_a^{(r)}}
\left\|
s_{\tau,j}^\star(X_\tau)
-
s_{\tau,j}^{\star,(r)}(X_{\tau,j-r:j+r})
\right\|^2d\tau
\right)^{1/2}
\le
\sqrt{m_r}\,C_{\mathrm{tail}}\frac{\rho^{r+1}}{1-\rho},
\]
and averaging over \(a\) proves the window-aggregated display. For the full-vector quantity, write
\[
\varepsilon_{\mathrm{tail}}^2(r)
=
\int_0^1
\sum_{\ell=1}^L
\mathbb E
\left\|
s_{\tau,\ell}^\star(X_\tau)
-
s_{\tau,\ell}^{\star,(r)}(X_{\tau,\ell-r:\ell+r})
\right\|^2d\tau .
\]
Each summand is bounded by
\(C_{\mathrm{tail}}^2\rho^{2(r+1)}/(1-\rho)^2\). Summing over \(L\) frames and taking the square
root gives the full-vector inequality. This is the formal distinction between normalized
per-frame tail, window-aggregated tail, and full-vector tail.
\end{proof}

\begin{theorem}[Localized Euler--Maruyama discretization from clean drift increments]
\label{thm:localized_vp_discretization}
Under Module E, let
\[
0=\tau_0<\tau_1<\cdots<\tau_T=1,\qquad
h_n:=\tau_n-\tau_{n-1},\qquad
h_{\max}:=\max_{1\le n\le T} h_n,
\]
and
\[
\bar\beta_n:=h_n^{-1}\int_{\tau_{n-1}}^{\tau_n}\beta(u)\,du,
\]
and define the exact-variance nonuniform Euler--Maruyama reverse sampler
\begin{equation}
Y_{n-1}
=
Y_n
+h_n\left[\frac12\beta(\tau_n)Y_n+\beta(\tau_n)\sigma_{\tau_n}(Y_n)\right]
+\sqrt{\bar\beta_n h_n}\,\xi_n,
\label{eq:vp_euler_sampler_nonuniform}
\end{equation}
with \(\xi_n\sim N(0,I_{d_v})\) independent. Let \(P_{\Pi,q_1}(s^{\star,(r)})\) be the law
generated from \(q_1^{\mathrm{vid}}\) by \eqref{eq:vp_euler_sampler_nonuniform} with the exact
localized score \(s^{\star,(r)}\), and let \(P_{\infty,q_1}(s^{\star,(r)})\) be the law of the
corresponding continuous-time reverse SDE. Then
\begin{equation}
\mathrm{TV}\!\left(P_{\Pi,q_1}(s^{\star,(r)}),P_{\infty,q_1}(s^{\star,(r)})\right)
\le
\left\{
C_\beta\Gamma_r
\left[
L\,k_{\mathrm{EM}}(r)\,h_{\max}
+L h_{\max}^2
\right]
\right\}^{1/2},
\label{eq:localized_vp_disc_global_nonuniform}
\end{equation}
In particular, on the uniform grid \(h_{\max}=1/T\), the full-TV bound is
\begin{align}
\mathrm{TV}\!\left(P_{T,q_1}(s^{\star,(r)}),P_{\infty,q_1}(s^{\star,(r)})\right)
&\le
\left\{
C_\beta\Gamma_r
\left[
\frac{L\,k_{\mathrm{EM}}(r)}{T}
+LT^{-2}
\right]
\right\}^{1/2},
\label{eq:localized_vp_disc_global}
\end{align}
\end{theorem}

\begin{proof}
Let \(Q^\Pi\) be the path law of the continuous Euler interpolation driven by the exact localized
score. It has the same diffusion coefficient \(\sqrt{\beta(\tau)}I\) as the continuous localized
reverse SDE and freezes only the drift on each interval. On
\([\tau_{n-1},\tau_n]\), the continuous localized reverse drift is \(b_t^{(r)}(Y_t)\), whereas
the interpolation uses \(b_{\tau_n}^{(r)}(Y_{\tau_n})\). In increasing reverse time
\(u=1-\tau\), \(Y_{\tau_n}\) is the adapted current endpoint of this interval, so the standard
Euler-interpolation Girsanov exponential is covered by Module E. Girsanov's theorem, data processing to
the terminal law, and Pinsker's inequality give
\[
\mathrm{TV}\!\left(P_{\Pi,q_1}(s^{\star,(r)}),P_{\infty,q_1}(s^{\star,(r)})\right)^2
\le
C_\beta
\int_0^1
\mathbb E_{Q^\Pi}
\|b_t^{(r)}(Y_t)-b_{\tau_n}^{(r)}(Y_{\tau_n})\|^2dt,
\]
where \(t\in[\tau_{n-1},\tau_n]\) in the integrand and \(C_\beta\) depends only on
\(\beta_{\min},\beta_{\max}\). Applying \eqref{eq:clean_em_full_increment} and summing over the
partition yields
\[
\begin{aligned}
\sum_{n=1}^T
\int_{\tau_{n-1}}^{\tau_n}
\Gamma_r L
\left[
k_{\mathrm{EM}}(r)(\tau_n-t)+h_n^2
\right]dt
&\le
\Gamma_r L
\left[
\frac{k_{\mathrm{EM}}(r)}{2}\sum_{n=1}^T h_n^2
+\sum_{n=1}^T h_n^3
\right]\\
&\le
C\Gamma_r
\left[
Lk_{\mathrm{EM}}(r)h_{\max}+Lh_{\max}^2
\right],
\end{aligned}
\]
where \(\sum_nh_n=1\), \(\sum_n h_n^2\le h_{\max}\), and
\(\sum_nh_n^3\le h_{\max}^2\). This proves
\eqref{eq:localized_vp_disc_global_nonuniform} after absorbing numerical constants into
\(C_\beta\).

\end{proof}

\begin{proof}[Proof of Proposition~\ref{thm:vp_video_concrete}]
By the triangle inequality,
\[
\begin{aligned}
\mathrm{TV}(P_{T,\pi_1}(\hat s),q_0^{\mathrm{vid}})
&\le
\mathrm{TV}(P_{T,\pi_1}(\hat s),P_{T,q_1}(\hat s))\\
&\quad+
\mathrm{TV}(P_{T,q_1}(\hat s),P_{T,q_1}(s^{\star,(r)}))\\
&\quad
+\mathrm{TV}(P_{T,q_1}(s^{\star,(r)}),P_{\infty,q_1}(s^{\star,(r)}))\\
&\quad
+\mathrm{TV}(P_{\infty,q_1}(s^{\star,(r)}),P_{\infty,q_1}(s^\star))\\
&\quad
+\mathrm{TV}(P_{\infty,q_1}(s^\star),q_0^{\mathrm{vid}}).
\end{aligned}
\]
The last term is zero by Lemma~\ref{lem:exact_reverse_recovery}. The remaining four terms are
exactly the modules in
\eqref{eq:full_init_module}--\eqref{eq:full_tail_inf_module}, proving
\eqref{eq:vp_video_modular_full_exact}. The initialization module is bounded by applying the
learned Euler sampler as a common Markov kernel to \(\pi_1\) and \(q_1^{\mathrm{vid}}\), then using
data processing and Lemma~\ref{lem:vp_terminal_prior}. This gives
\eqref{eq:vp_video_modular_full}.

\end{proof}

\begin{proof}[Proof of Theorem~\ref{thm:buffered_finite_propagation}]
For the observed set \(I\subset J\), define the full-state row hybrid
\[
c_i(t,x)=\begin{cases}
b_i(t,x),&i\in J,\\
\widetilde b_i(t,x),&i\notin J.
\end{cases}
\]
Unlike a restricted subsystem, this is a diffusion on every frame coordinate. The triangle
inequality gives
\begin{align*}
\mathrm{TV}(\mathbf P_I^b,\mathbf P_I^{\widetilde b})
&\le\mathrm{TV}(\mathbf P_I^b,\mathbf P_I^c)\\
&\quad+\mathrm{TV}(\mathbf P_I^c,\mathbf P_I^{\widetilde b}).
\end{align*}
The second comparison changes drift only on \(J\). Ordinary path-space Girsanov, projection to the
observed path, and Pinsker therefore give
\[
\mathrm{TV}(\mathbf P_I^c,\mathbf P_I^{\widetilde b})
\le\frac12\left[
\mathbb E_{\widetilde b}\int_0^H\sum_{j\in J}
\|\sigma_j^{-1}\delta_j(t,Y_t)\|^2dt
\right]^{1/2}=\tfrac12\mathcal E_J.
\]

For the first comparison, under a probability measure \(\mathbb P\) run \(X\) with drift \(b\),
and from the same initial state and Brownian motion run
\[
dZ_i=c_i(t,Z)dt+\sigma_i(t)dW_i+\sigma_i(t)u_i(t)dt,
\]
where
\[
u_i=\sigma_i^{-1}\{b_i(t,X)-c_i(t,Z)\}\quad(i\in I),
\qquad u_i=0\quad(i\notin I).
\]
Because \(c_i=b_i\) on \(I\), pathwise uniqueness gives \(X_I=Z_I\). Under the tilted measure
\[
\frac{d\mathbb Q}{d\mathbb P}
=\exp\!\left\{-\int_0^H u_t\,dW_t-\frac12\int_0^H\|u_t\|^2dt\right\},
\]
the process \(Z\) has the uncontrolled \(c\)-law. Data processing and Pinsker yield
\begin{equation}
\mathrm{TV}(\mathbf P_I^b,\mathbf P_I^c)
\le\mathrm{TV}(\mathbb P,\mathbb Q)
\le\frac12\left(\mathbb E_{\mathbb P}\int_0^H\|u_t\|^2dt\right)^{1/2}.
\label{eq:coalescing_control_tv}
\end{equation}

Let \(D=X-Z\). On \(I\), \(D_I=0\). On the other coordinates, the influence assumption gives
\[
\|D_i(t)\|\le\int_0^t\sum_j a_{ij}(s)\|D_j(s)\|ds
+\int_0^t\mathbf 1_{\{i\notin J\}}\|\delta_i(s,Z_s)\|ds.
\]
Here \(d(I,J^c):=\min_{i\in I,j\notin J}|i-j|\); when \(J^c=\varnothing\), the exterior term is
zero. Iterating this Volterra inequality produces the usual time-ordered Dyson series. Because each
factor \(A(t)=(a_{ij}(t))\) moves influence by at most \(R\), a forcing term in \(J^c\) requires
at least \(q=\lceil d(I,J^c)/R\rceil\) factors before it can enter the control on \(I\). The
row-sum bound gives the scalar convolution kernel
\[
k_q(t)\le\kappa\Theta_{q-1}(\kappa t),
\qquad
\int_0^Hk_q(t)dt\le\Theta_q(\kappa H).
\]
Applying Minkowski followed by Young's \(L^2\) convolution inequality, and summing the \(|I|\)
control blocks, gives
\[
\left(\mathbb E\int_0^H\|u_t\|^2dt\right)^{1/2}
\le s_\sigma\sqrt{|I|}\,\Theta_q(\kappa H)
\left[\int_0^H\sup_{j\notin J}
\mathbb E_{\mathbb P}\|\delta_j(t,Z_t)\|^2dt\right]^{1/2}.
\]
Substitution into \eqref{eq:coalescing_control_tv} proves the result. Finally,
\(
\Theta_q(z)=\frac{z^q}{q!}\sum_{m\ge0}z^m q!/(q+m)!
\le e^zz^q/q!
\), proving the factorial leakage display.
\end{proof}

\begin{proposition}[No finite-cutoff propagation]
\label{prop:factorial_buffer_sharpness}
Fix \(H,\sigma,\kappa>0\), \(\gamma>2\kappa\), and an integer \(q\ge1\). Let \(G_q\) be the
adjacency matrix of the path on vertices \(0,\ldots,q\), set
\(A=-\gamma I+\kappa G_q\), and consider, from the common deterministic initial state zero,
\begin{align*}
dX_t&=AX_t\,dt+\sigma\,dW_t,\\
d\widetilde X_t&=(A\widetilde X_t+a e_q)\,dt+\sigma\,dW_t,
\end{align*}
where \(a\ne0\). Their coordinate-zero terminal laws have equal variance and satisfy
\begin{equation}
\mathrm{TV}\!\left(\mathcal L(X_H^{(0)}),
\mathcal L(\widetilde X_H^{(0)})\right)
\ge \phi(1/2)\min\!\left\{1,
\frac{|a|\sqrt{2(\gamma-2\kappa)}}{\sigma}
e^{-\gamma H}\frac{\kappa^qH^{q+1}}{(q+1)!}\right\},
\label{eq:factorial_buffer_lower}
\end{equation}
where \(\phi\) is the standard-normal density. Set the constant VP rate to
\(\beta=\sigma^2\). Both
drifts are induced by Gaussian score fields:
\[
s(x)=-Qx,\qquad \widetilde s(x)=-Qx+(a/\beta)e_q,
\qquad
Q=\left(\tfrac12+\frac{\gamma}{\beta}\right)I
-\frac{\kappa}{\beta}G_q\succ0.
\]
Thus even within Gaussian score fields, a constant perturbation \(q\) nearest-neighbor hops from
the observed coordinate can produce factorial-order leakage, excluding any general finite cutoff.
The construction does not match the constants or exact \(q\)-dependence in
Theorem~\ref{thm:buffered_finite_propagation}. It is score-compatible under the VP sampler
parametrization, but the time-independent Gaussian fields are not asserted to form a
time-consistent family of exact VP forward marginals.
\end{proposition}

\begin{proof}
The two terminal laws are one-dimensional Gaussians with the same variance. Their mean difference
at coordinate zero is
\[
m_0=a\int_0^H[e^{Au}]_{0q}\,du
=a\int_0^He^{-\gamma u}[e^{\kappa G_qu}]_{0q}\,du.
\]
Every entry in the power series for \(e^{\kappa G_qu}\) is nonnegative. No walk shorter than
\(q\) connects \(q\) to zero, and exactly one length-\(q\) walk does, so
\[
|m_0|\ge |a|e^{-\gamma H}\int_0^H\frac{(\kappa u)^q}{q!}\,du
=|a|e^{-\gamma H}\frac{\kappa^qH^{q+1}}{(q+1)!}.
\]
Because \(A\) is symmetric and
\(\lambda_{\max}(A)\le-(\gamma-2\kappa)\), the common coordinate variance \(v_0\) obeys
\[
v_0=\sigma^2\int_0^H[e^{2Au}]_{00}\,du
\le\sigma^2\int_0^He^{-2(\gamma-2\kappa)u}\,du
\le\frac{\sigma^2}{2(\gamma-2\kappa)}.
\]
For equal-variance one-dimensional Gaussians,
\(\mathrm{TV}=2\Phi(|m_0|/(2\sqrt{v_0}))-1\). The elementary inequality
\(2\Phi(z/2)-1\ge\phi(1/2)\min\{1,z\}\) for \(z\ge0\), followed by the two preceding displays,
gives \eqref{eq:factorial_buffer_lower}. Finally,
\(\lambda_{\min}(Q)\ge\tfrac12+(\gamma-2\kappa)/\beta>0\), and
\(\tfrac12\beta x+\beta s(x)=Ax\), while
\(\tfrac12\beta x+\beta\widetilde s(x)=Ax+ae_q\). The displayed fields are the scores of
\(N(0,Q^{-1})\) and \(N(Q^{-1}(a/\beta)e_q,Q^{-1})\), respectively.
\end{proof}

\begin{proof}[Proof of Corollary~\ref{cor:training_law_local}]
The exact VP reverse initialized from \(q_1\) has marginal \(q_{1-t}\), so
\(\mathcal E_J=\epsilon_J\). For the exterior term, let
\(\nu_{t,j}=(T_{t,j})_{\#}\mu_t\),
\(\bar\nu_{t,j}=(T_{t,j})_{\#}q_{1-t}\), and
\(r_{t,j}=d\nu_{t,j}/d\bar\nu_{t,j}\). H\"older's inequality gives
\begin{align*}
\mathbb E_{\mathbb P}\|\delta_j(t,Z_t)\|^2
&=\int\|y\|^2r_{t,j}(y)\,d\bar\nu_{t,j}(y)\\
&\le\|r_{t,j}\|_{L^p(\bar\nu_{t,j})}
\left(\mathbb E_{q_{1-t}}\|\delta_j(t,X)\|^{2p'}\right)^{1/p'}.
\end{align*}
Taking the exterior supremum and integrating yields
\(\mathcal E_{J^c}^2\le\Lambda_p\epsilon_{J^c,p}^2\). Substitution into
Theorem~\ref{thm:buffered_finite_propagation} proves
\eqref{eq:training_law_local}. When \(p=2\),
\(\Lambda_2= (1+\chi_\star^2)^{1/2}\), where
\(\chi_\star^2=\mathop{\mathrm{ess\,sup}}_{t,j\notin J}
\chi^2(\nu_{t,j}\|\bar\nu_{t,j})\), which gives the stated fourth-root multiplier.
Whenever \(\mu_t\ll q_{1-t}\), conditional Jensen gives explicitly
\[
\left\|\frac{d((T_{t,j})_{\#}\mu_t)}{d((T_{t,j})_{\#}q_{1-t})}\right\|_
 {L^p((T_{t,j})_{\#}q_{1-t})}
\le
\left\|\frac{d\mu_t}{dq_{1-t}}\right\|_{L^p(q_{1-t})}.
\]
Thus the residual pushforward ratio is the less dimension-sensitive assumption.
\end{proof}

\begin{theorem}[Buffered finite propagation for Gaussian Euler chains]
\label{thm:buffered_euler_supp}
Let \(0=t_0<\cdots<t_N=H\), \(h_n=t_{n+1}-t_n\), and consider two chains on
\(L\) frame blocks, with a common initial law,
\begin{align*}
X_{n+1,i}
&=X_{n,i}+h_nb_{n,i}(X_n)+\sqrt{h_n}\,V_{n,i}^{1/2}\xi_{n+1,i},\\
\widetilde X_{n+1,i}
&=\widetilde X_{n,i}+h_n\widetilde b_{n,i}(\widetilde X_n)
+\sqrt{h_n}\,V_{n,i}^{1/2}\widetilde\xi_{n+1,i}.
\end{align*}
The innovations are independent standard Gaussian blocks, and every deterministic
\(V_{n,i}\) is positive definite. Set
\[
s_V:=\max_{0\le n<N,\,1\le i\le L}
\|V_{n,i}^{-1/2}\|_{\mathrm{op}}<\infty.
\]
Suppose \(b_n\) has range \(R\ge1\) and deterministic block influences satisfying
\[
\|b_{n,i}(x)-b_{n,i}(y)\|
\le\sum_j a_{ij}^{(n)}\|x_j-y_j\|,\qquad
a_{ij}^{(n)}=0\ \text{if }|i-j|>R,\qquad
\max_{n,i}\sum_j a_{ij}^{(n)}\le\kappa.
\]
Fix \(I\subset J\), put
\[
q=\left\lceil\frac{d(I,J^c)}R\right\rceil,
\qquad \delta_n=b_n-\widetilde b_n,
\]
with \(q=\infty\) when \(J^c=\varnothing\),
and define the row hybrid by \(c_{n,i}=b_{n,i}\) on \(J\) and
\(c_{n,i}=\widetilde b_{n,i}\) on \(J^c\). On a common initial state and Gaussian
innovations, run the \(b\)-chain \(X\) together with
\[
Z_{n+1,i}=Z_{n,i}+h_nc_{n,i}(Z_n)
+\sqrt{h_n}\,V_{n,i}^{1/2}(\xi_{n+1,i}+u_{n,i}),
\]
where
\[
u_{n,i}=\sqrt{h_n}\,V_{n,i}^{-1/2}
\{b_{n,i}(X_n)-c_{n,i}(Z_n)\}\mathbf 1_{\{i\in I\}}.
\]
Let \(\mathbb P\) denote this controlled-coupling law and define
\begin{align*}
\mathcal E_{J,\Pi}^2
&:=\sum_{n=0}^{N-1}h_n\,
\mathbb E_{\widetilde b}\sum_{j\in J}
\|V_{n,j}^{-1/2}\delta_{n,j}(\widetilde X_n)\|^2,\\
\mathcal E_{J^c,\Pi}^2
&:=\sum_{n=0}^{N-1}h_n\sup_{j\notin J}
\mathbb E_{\mathbb P}\|\delta_{n,j}(Z_n)\|^2.
\end{align*}
Assume these quantities and the control energy are finite. For the elementary symmetric
polynomial \(e_k\), with \(e_0=1\), define
\[
\Lambda_{q,\Pi}(\kappa)
:=\sum_{k=q}^{N-1}\kappa^ke_k(h_0,\ldots,h_{N-1}).
\]
Then the observed grid-path laws, and hence their endpoint marginals, satisfy
\begin{align}
&\mathrm{TV}\!\left(
\mathcal L((X_{n,I})_{n=0}^N),
\mathcal L((\widetilde X_{n,I})_{n=0}^N)\right)\nonumber\\
&\qquad\le\tfrac12\mathcal E_{J,\Pi}
+\tfrac12s_V\sqrt{|I|}\,
\Lambda_{q,\Pi}(\kappa)\mathcal E_{J^c,\Pi}.
\label{eq:buffered_euler_stability_supp}
\end{align}
Moreover,
\[
\Lambda_{q,\Pi}(\kappa)
\le\sum_{k=q}^{N-1}\frac{(\kappa H)^k}{k!}
\le\Theta_q(\kappa H).
\]
If \(J^c=\varnothing\), the exterior term is zero. If \(q\ge N\), the first sum is empty:
an \(N\)-step explicit Euler chain has only \(N-1\) opportunities for a newly introduced
exterior drift perturbation to propagate into an observed-coordinate drift.
\end{theorem}

\begin{proof}
For the row hybrid \(c\), the Markov-chain KL rule and the common-covariance Gaussian formula give
exactly
\[
D_{\mathrm{KL}}(\mathbf P^{\widetilde b}\|\mathbf P^c)
=\tfrac12\mathcal E_{J,\Pi}^2.
\]
Projection to the observed grid path and Pinsker contribute \(\mathcal E_{J,\Pi}/2\).

In the controlled coupling, induction gives \(X_{n,I}=Z_{n,I}\) at every grid point. The
predictable Gaussian likelihood ratio
\[
\prod_{n=0}^{N-1}
\exp\{-u_n^\top\xi_{n+1}-\tfrac12\|u_n\|^2\}
\]
changes the controlled \(Z\)-chain into the uncontrolled \(c\)-chain. Finite predictability makes
this product a mean-one likelihood ratio; no continuous-time Novikov condition is being invoked.
Moreover,
\[
D_{\mathrm{KL}}(\mathbb P\|\mathbb Q)
=\mathbb E_{\mathbb P}\sum_n
\{u_n^\top\xi_{n+1}+\tfrac12\|u_n\|^2\}
=\tfrac12\mathbb E_{\mathbb P}\sum_n\|u_n\|^2,
\]
because the predictable cross terms have zero mean.
Consequently,
\begin{equation}
\mathrm{TV}(\mathbf P_I^b,\mathbf P_I^c)
\le\tfrac12\left(\mathbb E_{\mathbb P}
\sum_{n=0}^{N-1}\|u_n\|^2\right)^{1/2}.
\label{eq:euler_control_tv_supp}
\end{equation}

Write \(D_n=X_n-Z_n\). Since \(D_{n,I}=0\), the remaining blocks obey
\[
\|D_{n+1,i}\|
\le\|D_{n,i}\|+h_n\sum_j a_{ij}^{(n)}\|D_{n,j}\|
+h_n\mathbf 1_{\{i\notin J\}}\|\delta_{n,i}(Z_n)\|.
\]
The discrete Duhamel expansion contains ordered products of \(I+h_nA_n\). Every term carrying a
forcing block from \(J^c\) into a control block in \(I\) contains at least \(q\) influence
factors. For \(n>\ell\), its scalar row-sum kernel is bounded by
\[
K_{n\ell}\le
\sum_{k=q}^{n-\ell}\kappa^k
e_{k-1}(h_{\ell+1},\ldots,h_{n-1}).
\]
For each \(k\), choosing the smallest, respectively largest, selected time index gives the
identities
\begin{align*}
\sum_{\ell<n}h_\ell e_{k-1}(h_{\ell+1},\ldots,h_{n-1})
&=e_k(h_0,\ldots,h_{n-1}),\\
\sum_{n>\ell}h_n e_{k-1}(h_{\ell+1},\ldots,h_{n-1})
&=e_k(h_{\ell+1},\ldots,h_{N-1}).
\end{align*}
Both are bounded by \(e_k(h_0,\ldots,h_{N-1})\). Summing over \(k\) therefore gives
\[
\sup_n\sum_{\ell<n}h_\ell K_{n\ell}
\le\Lambda_{q,\Pi}(\kappa),
\qquad
\sup_\ell\sum_{n>\ell}h_nK_{n\ell}
\le\Lambda_{q,\Pi}(\kappa).
\]
Take \(L^2(\mathbb P)\) norms before applying the spatial row-sum bound. The resulting exterior
quantity is
\[
g_n:=\sup_{j\notin J}
\bigl(\mathbb E\|\delta_{n,j}(Z_n)\|^2\bigr)^{1/2},
\]
not the expectation of a spatial supremum. Weighted Schur's test in the time indices, followed by
the sum over the \(|I|\) control blocks, yields
\[
\mathbb E_{\mathbb P}\sum_n\|u_n\|^2
\le s_V^2|I|\Lambda_{q,\Pi}(\kappa)^2\mathcal E_{J^c,\Pi}^2.
\]
Combine this with \eqref{eq:euler_control_tv_supp} and the hybrid comparison. Finally,
\(e_k(h_0,\ldots,h_{N-1})\le H^k/k!\), proving the stated truncated Poisson-tail bound.
\end{proof}

\paragraph{VP-Euler specialization and its limit.}
For the VP specialization set \(H=1\). After reindexing the paper's sampler in increasing reverse
time, put \(\vartheta_n=1-t_n\) and set
\[
\bar\beta_n^{\leftarrow}:=h_n^{-1}
\int_{\vartheta_{n+1}}^{\vartheta_n}\beta(s)ds.
\]
Then \(V_{n,i}=\bar\beta_n^{\leftarrow}I\) and
\(\delta_{n,i}=\beta(\vartheta_n)
(\widehat s_{\vartheta_n,i}-s^\star_{\vartheta_n,i})\). Thus
\(s_V\le\beta_{\min}^{-1/2}\), and the interior energy becomes
\[
\sum_n\frac{h_n\beta(\vartheta_n)^2}{\bar\beta_n^{\leftarrow}}
\mathbb E_{\widetilde b}\sum_{j\in J}
\|\widehat s_{\vartheta_n,j}-s^\star_{\vartheta_n,j}\|^2.
\]
This expectation is under the reference Euler rollout, not automatically under
\(q_{\vartheta_n}\): even an exact-score Euler chain does not generally have the exact forward-noising
marginals at grid times. Converting it to a denoising-training-law quantity therefore requires the
local analogue of Module~S or another explicit change-of-measure bound. The theorem also relies on
nonsingular, state-independent, block-diagonal Gaussian innovations; deterministic final steps,
state-dependent covariance, or cross-frame-correlated innovations require a different argument.

\paragraph{Exponentially localized variant.}
If finite range is replaced by
\(
\sup_i\sum_j e^{\alpha|i-j|}a_{ij}(t)\le\kappa_\alpha(t)
\), conjugating the influence matrices by the exponential weight gives leakage
\[
e^{-\alpha d(I,J^c)}\left\{
\exp\!\left(\int_0^H\kappa_\alpha(t)dt\right)-1\right\}.
\]
This variant still analyzes a full-system hybrid and therefore does not require overlapping
subsystems to be closed.

\subsection{Explicit Full-Law Instantiation}
\label{app:component_estimates}

For the VP terminal law,
\[
X_1=a_1X_0+\sigma_1Z,\qquad Z\sim N(0,I_{d_v}),
\]
Lemma~\ref{lem:vp_terminal_prior} gives
\begin{equation}
\mathrm{TV}(q_1^{\mathrm{vid}},\pi_1)
\lesssim a_1R_0+\sqrt{Ld_f}\,a_1^2 .
\label{eq:init_hyper_bound}
\end{equation}
Define the explicit transfer contributions
\[
\mathfrak U_{\mathrm{app}}(r,T):=
\sqrt{\mathfrak T_{\mathrm{app}}(r,T)}.
\]

\begin{proposition}[Concrete full-law module instantiation]
\label{prop:module_instantiation}
Suppose the main paper's reverse-process regularity and moment conditions hold, Modules E and S
hold, and the full-vector local-score oracle bound
\eqref{eq:score_oracle_full} is available. Then
\begin{align}
\mathfrak E_{\mathrm{app}}^{\mathrm{full}}(r)
&\lesssim
\mathfrak S_{\mathrm{full}}(r)+\mathfrak U_{\mathrm{app}}(r,T),
\label{eq:module_score_instantiation}\\
\Psi_{\infty,\mathrm{full}}(r)
&\lesssim \varepsilon_{\mathrm{tail}}(r),
\label{eq:module_tail_instantiation}\\
\mathfrak D_{\mathrm{full}}(r,T)
&\le
\left\{
C_\beta\Gamma_r
\left[
\frac{L\,k_{\mathrm{EM}}(r)}{T}+LT^{-2}
\right]
\right\}^{1/2}.
\label{eq:module_disc_instantiation_full}
\end{align}
Consequently the full-law error is at most
\begin{align*}
&a_1R_0+\sqrt{Ld_f}\,a_1^2
+\mathfrak S_{\mathrm{full}}(r)+\varepsilon_{\mathrm{tail}}(r)\\
&\qquad
+\mathfrak U_{\mathrm{app}}(r,T)
+\left\{
C_\beta\Gamma_r
\left[
\frac{L\,k_{\mathrm{EM}}(r)}{T}+LT^{-2}
\right]
\right\}^{1/2},
\end{align*}
up to schedule-dependent constants.
\end{proposition}

\begin{proof}
For the learned-to-local comparison, apply
Lemma~\ref{lem:discrete_score_perturbation} and then the oracle
\eqref{eq:score_oracle_full}. For the continuous tail comparison, apply
Lemma~\ref{lem:localized_replacement}. The first step retains, rather than absorbs, the Module-S
remainder. The discretization display is
Theorem~\ref{thm:localized_vp_discretization}; combining the three bounds with
Theorem~\ref{thm:vp_video_concrete} proves the final display.
\end{proof}

For a local window, Theorem~\ref{thm:buffered_finite_propagation} can be applied separately to
each drift replacement. A clip-length-uniform consequence then requires the residual energies in
the chosen buffer, the exterior energy, and the influence constants to be uniform in \(L\).
The Gaussian theorem bypasses these requirements by direct covariance comparison.

\begin{proposition}[Score oracle from empirical-process control]
\label{prop:score_oracle}
Fix a radius \(r\). Suppose the denoising-score loss class is uniformly sub-Gaussian with envelope
constant \(C_{\mathrm{stat}}\) and is \(C_{\mathrm{loss}}\)-Lipschitz in the score prediction
under the sup norm on the relevant tube (for example, predictions and denoising targets are
uniformly bounded or truncated, with tube-tail error included in \(C_{\mathrm{stat}}\)). Suppose
every score block in the \(p\)-effective-parameter class \(\mathcal F\) is radius-\(r\) measurable
and the class has covering entropy
\[
\log N(\eta,\mathcal F,\|\cdot\|_\infty)\le p\log(en/\eta)
\]
on the relevant tube. If \(\hat s\) is trained on \(n\) independent noisy video-time samples, with
time uniform on \([0,1]\) or importance weighted to that law, and
its empirical loss is within \(\Delta_{\mathrm{opt}}(K)\) of the empirical minimum after \(K\)
optimization steps, then with probability at least \(1-\delta\),
\begin{equation}
\int_0^1
\mathbb E_{X_\tau\sim q_\tau^{\mathrm{vid}}}
\|\hat s_\tau(X_\tau)-s^{\star,(r)}_\tau(X_\tau)\|^2d\tau
\le
\varepsilon_{\mathrm{app,full}}^2(\mathcal F,r)
+C_{\mathrm{stat}}
\sqrt{\frac{p\log(en)+\log(1/\delta)}{n}}
+\Delta_{\mathrm{opt}}(K),
\label{eq:score_oracle_full}
\end{equation}
and
\begin{align}
&\int_0^1
\frac1L\sum_{\ell=1}^L
\mathbb E_{X_\tau\sim q_\tau^{\mathrm{vid}}}
\|\hat s_{\tau,\ell}(X_\tau)-s^{\star,(r)}_{\tau,\ell}(X_\tau)\|^2d\tau
\nonumber\\
&\qquad\le
\varepsilon_{\mathrm{app,fr}}^2(\mathcal F,r)
+C_{\mathrm{stat}}
\sqrt{\frac{p\log(en)+\log(1/\delta)}{n}}
+\Delta_{\mathrm{opt}}(K).
\label{eq:score_oracle_frame}
\end{align}
where \(C_{\mathrm{stat}}\) is a loss-envelope/sub-Gaussian constant,
\(\varepsilon_{\mathrm{app,full}}\) and \(\varepsilon_{\mathrm{app,fr}}\) are the best-in-class
full-vector and frame-normalized errors relative to \(s^{\star,(r)}\), and
\(\Delta_{\mathrm{opt}}(K)\) is the optimization gap. The constants and effective parameter count
\(p\) may scale with \(L\) unless architecture or data-sharing controls them. Define
\begin{align}
\mathfrak S_{\mathrm{full}}(r)
&:=
\left[
\varepsilon_{\mathrm{app,full}}^2(\mathcal F,r)
+C_{\mathrm{stat}}
\sqrt{\frac{p\log(en)+\log(1/\delta)}{n}}
+\Delta_{\mathrm{opt}}(K)
\right]^{1/2},
\label{eq:S_full_def}\\
\mathfrak S_{\mathrm{fr}}(r)
&:=
\left[
\varepsilon_{\mathrm{app,fr}}^2(\mathcal F,r)
+C_{\mathrm{stat}}
\sqrt{\frac{p\log(en)+\log(1/\delta)}{n}}
+\Delta_{\mathrm{opt}}(K)
\right]^{1/2}.
\label{eq:S_frame_def}
\end{align}
\end{proposition}

\begin{proof}
The population score loss differs from the integrated squared score error by the usual
score-matching identity, up to constants independent of the learned score
\citep{hyvarinen2005score,vincent2011denoising}. Write \(\mathcal L_{\mathrm{full}}(f)\) for the
population denoising-score loss corresponding to the full-vector score and
\(\widehat{\mathcal L}_{\mathrm{full}}(f)\) for its empirical version. By the score-matching
identity and conditional-projection orthogonality, every radius-\(r\)-measurable \(f\) satisfies
\[
\mathcal L_{\mathrm{full}}(f)-\inf_{g}\mathcal L_{\mathrm{full}}(g)
=
\int_0^1
\mathbb E\|f_\tau(X_\tau)-s^{\star,(r)}_\tau(X_\tau)\|^2d\tau
+\varepsilon_{\mathrm{tail}}^2(r),
\]
up to the fixed normalization convention of the loss. The tail term is constant across
\(f\in\mathcal F\), so it cancels in every excess-risk comparison. The analogous identity holds
for the averaged per-frame loss, with its corresponding frame normalization.

A standard covering argument applies because the assumed loss-Lipschitz property transfers the
displayed predictor cover to a loss-class cover. Sub-Gaussian concentration
\citep{boucheron2013concentration,wainwright2019high} gives, uniformly over \(f\in\mathcal F\),
\[
\left|\mathcal L(f)-\widehat{\mathcal L}_n(f)\right|
\le
C_{\mathrm{stat}}
\sqrt{\frac{p\log(en)+\log(1/\delta)}{n}}
\]
with probability at least \(1-\delta\), separately for the full-vector loss and for the averaged
per-frame loss after adjusting constants. Let \(f^\star_{\mathcal F}\) be a population minimizer
in \(\mathcal F\). If the optimizer returns \(\hat s\) with empirical excess at most
\(\Delta_{\mathrm{opt}}(K)\), then
\[
\begin{aligned}
\mathcal L(\hat s)-\mathcal L(f^\star_{\mathcal F})
&\le
\widehat{\mathcal L}_n(\hat s)-\widehat{\mathcal L}_n(f^\star_{\mathcal F})
+2\sup_{f\in\mathcal F}
|\mathcal L(f)-\widehat{\mathcal L}_n(f)|\\
&\le
\Delta_{\mathrm{opt}}(K)
+2C_{\mathrm{stat}}
\sqrt{\frac{p\log(en)+\log(1/\delta)}{n}}.
\end{aligned}
\]
Absorbing the numerical factor into \(C_{\mathrm{stat}}\) and adding the approximation error
\(\varepsilon_{\mathrm{app,full}}^2(\mathcal F,r)\) gives
\eqref{eq:score_oracle_full}. Applying the same argument to the averaged per-frame loss gives
\eqref{eq:score_oracle_frame}. The proposition is a sufficient condition for the score-oracle
bounds used in the sampling analysis; sharper Rademacher, PAC-Bayes, stability, or
architecture-specific bounds can be substituted without changing the sampling analysis. It should
not be read as an architecture-independent guarantee that the statistical term is free of
\(L\)-dependence; any such improvement must come from the score class or data-sharing structure
used to prove the oracle.
\end{proof}

\section{Examples and Separation Results}
\label{app:examples}

\subsection{Gaussian Markov video model}

Consider a latent Gaussian video process
\[
Z^{(\ell)}=\rho Z^{(\ell-1)}+\xi_\ell,\qquad
\xi_\ell\sim N(0,\sigma_\xi^2 I_{k_f}),\qquad |\rho|<1,
\]
and full-rank observations \(X^{(\ell)}=UZ^{(\ell)}\), where \(k_f=d_f\) and
\(U\in\mathbb R^{d_f\times d_f}\) is orthogonal. Stack the latent variables as
\(Z=(Z^{(1)},\ldots,Z^{(L)})\) and write
\(Q_Z=\mathrm{Cov}(Z)^{-1}\) and \(Q_X=\mathrm{Cov}(X)^{-1}\). The Gaussian AR density factors into one-step conditional terms,
so its negative log density is a sum of quadratic terms
\(\|z^{(\ell)}-\rho z^{(\ell-1)}\|^2/(2\sigma_\xi^2)\) plus the initial-state term. Therefore
\(Q_Z\) is block tridiagonal. The clean latent score \(s_Z^\star(z)=-Q_Zz\) is exactly
radius-one local in latent coordinates.

Now apply VP noising. With
\[
a_\tau:=\exp\!\left(-\frac12\int_0^\tau\beta(u)\,du\right),
\qquad
\sigma_\tau^2:=1-a_\tau^2,
\]
the noised covariance and precision are
\[
\Sigma_{X,\tau}=a_\tau^2\Sigma_X+\sigma_\tau^2I,
\qquad
Q_\tau=Q_X(a_\tau^2I+\sigma_\tau^2Q_X)^{-1},
\]
where \(Q_X=\Sigma_X^{-1}\) is block tridiagonal. Under the uniform upper and lower spectral bounds
of Theorem~\ref{thm:gaussian_ar_temporal_locality}, the shifted matrix is positive definite with
uniform bounds for every \(\tau\in[0,1]\). Classical decay results for inverses and functions of
banded matrices \citep{demko1984decay,benzi2007decay} imply that \(Q_\tau\)
has exponentially decaying temporal off-diagonal blocks: there
are constants \(C_\rho>0\) and \(\rho_{\mathrm{eff}}\in(0,1)\) such that
\[
\|Q_{\tau,\ell j}\|_{\mathrm{op}}
\le
C_\rho\rho_{\mathrm{eff}}^{|\ell-j|},
\]
where \(Q_\tau\) is the precision of \(X_\tau\). Hence the score
\(s_\tau^\star(x)=-Q_\tau x\) satisfies Assumption~\ref{ass:temporal_structure}(ii). If the
noised process has a uniformly bounded per-frame second moment, then truncating all blocks with
\(|j-\ell|>r\) gives
\[
\mathcal R_{\mathrm{tail}}(r)
\le
C_{\mathrm{tail}}\frac{\rho_{\mathrm{eff}}^{r+1}}{1-\rho_{\mathrm{eff}}}.
\]
The corresponding window-aggregated score tail satisfies
\[
\mathcal W_{\mathrm{tail}}^{(r)}
\le
\sqrt{m_r}\,
C_{\mathrm{tail}}\frac{\rho_{\mathrm{eff}}^{r+1}}{1-\rho_{\mathrm{eff}}},
\]
because a projected window contains at most \(m_r\) framewise score residuals.
Moreover, each radius-\(r\) latent block has dimension at most \((2r+1)k_f\), so
\[
k_{\mathrm{eff}}(r)\le (2r+1)k_f.
\]
This example realizes the two central quantities in the main theorem: local spatiotemporal
complexity grows linearly with the temporal window, while the omitted long-range score tail
decays geometrically.

\begin{proof}[Proof of Theorem~\ref{thm:gaussian_ar_temporal_locality}]
VP noising is an affine Gaussian transformation, so Gaussianity and the covariance formula are
immediate. The score of a nonsingular Gaussian is \(-\Sigma_\tau^{-1}x\). The decay of
\(\Sigma_\tau^{-1}\) follows from standard inverse-decay results for banded positive definite
matrices and their shifted inverses \citep{demko1984decay,benzi2007decay}.
For the truncation bound, compare the optimal conditional projection with the explicit linear
truncation that keeps only precision blocks in \(|j-\ell|\le r\). Since conditional expectation is
the \(L^2\)-optimal predictor from the local window, its residual is no larger than the residual of
this truncation. Minkowski's inequality and the uniform per-frame moment bound give
\[
\left(\mathbb E\left\|\sum_{|j-\ell|>r}
(\Sigma_\tau^{-1})_{\ell j}X_\tau^{(j)}\right\|^2\right)^{1/2}
\le C\sum_{|j-\ell|>r}\rho^{|\ell-j|}\le C'\rho^r.
\]
This step does not assume that omitted frames are independent. Squaring and taking the maximum
over frames proves the display. The full-vector statement follows by summing the same per-frame energy over
\(L\) frames, whereas normalized local-window quantities average \(O(1)\)-sized windows.
\end{proof}

\begin{proof}[Proof of Theorem~\ref{thm:gaussian_local_sampler}]
For a block matrix \(M=(M_{ij})\), define the block row-sum norm
\[
\|M\|_{\mathrm{br}}:=\max_i\sum_j\|M_{ij}\|_{\mathrm{op}}.
\]
This norm is submultiplicative. For symmetric block matrices,
\(\|M\|_{\mathrm{op}}\le\|M\|_{\mathrm{br}}\): apply the scalar comparison matrix with entries
\(\|M_{ij}\|_{\mathrm{op}}\), whose spectral norm is at most its maximum row sum. The inverse-decay argument used in
Theorem~\ref{thm:gaussian_ar_temporal_locality} gives, uniformly in \(L,\tau\),
\begin{equation}
\|Q_\tau\|_{\mathrm{br}}+\|\Sigma_\tau\|_{\mathrm{br}}\le C,
\qquad
\|Q_\tau-Q_\tau^{[R]}\|_{\mathrm{br}}\le C\rho^R.
\label{eq:gaussian_block_row_decay}
\end{equation}
Indeed, the second display follows by summing the geometric block tail; the first also uses
inverse decay of the clean banded precision to bound \(\|\Sigma_0\|_{\mathrm{br}}\). For large
enough \(R\), \eqref{eq:gaussian_block_row_decay} and the uniform spectral lower bound imply
\(Q_\tau^{[R]}\succ0\) by Weyl's inequality.

Reparameterize reverse time by \(u=1-\tau\), and write
\[
A_u=\beta(1-u)\{\tfrac12I-Q_{1-u}\},\qquad
A_u^{[R]}=\beta(1-u)\{\tfrac12I-Q_{1-u}^{[R]}\}.
\]
The exact reverse covariance \(S_u=\Sigma_{1-u}\), initialized from \(S_0=\Sigma_1\), solves
\[
\dot S_u=A_uS_u+S_uA_u^\top+\beta(1-u)I.
\]
Let \(S_u^{[R]}\) solve the analogous equation with \(A_u^{[R]}\) and the same initialization.
For \(D_u=S_u^{[R]}-S_u\),
\[
\dot D_u=A_u^{[R]}D_u+D_u(A_u^{[R]})^\top
+(A_u^{[R]}-A_u)S_u+S_u(A_u^{[R]}-A_u)^\top.
\]
All covariance and drift matrices here are symmetric, so their transpose has the same block
row-sum norm. Using this fact, submultiplicativity,
\eqref{eq:gaussian_block_row_decay}, and Gronwall gives
\begin{equation}
\sup_{u\le1}\|S_u^{[R]}-S_u\|_{\mathrm{br}}\le C\rho^R.
\label{eq:gaussian_cov_truncation}
\end{equation}

Starting the truncated reverse process from \(I\) rather than \(\Sigma_1\) changes its initial
covariance by
\[
I-\Sigma_1=a_1^2(I-\Sigma_0),
\]
whose block row norm is \(O(a_1^2)\). Propagation through the same linear equation and Gronwall
therefore add at most \(Ca_1^2\) to \eqref{eq:gaussian_cov_truncation}.

It remains to compare the continuous truncated covariance with its Euler recursion. Since
\(\beta\in C^1\),
\[
\partial_\tau Q_\tau=-Q_\tau(\partial_\tau\Sigma_\tau)Q_\tau,
\qquad
\partial_\tau\Sigma_\tau=(a_\tau^2)'(\Sigma_0-I).
\]
Submultiplicativity and the uniform block row-sum bounds on \(Q_\tau\) and \(\Sigma_0\) therefore
bound \(\partial_\tau Q_\tau\) uniformly; block truncation cannot increase this norm. Hence
\[
\sup_u\bigl(\|A_u^{[R]}\|_{\mathrm{br}}
+\|\partial_uA_u^{[R]}\|_{\mathrm{br}}\bigr)\le C
\]
independently of \(L,R\). The truncated covariance itself has uniformly bounded block row norm by
its linear covariance equation and Gronwall. Taylor expansion of that equation over one step shows that the
Euler covariance recursion has local defect \(O(T^{-2})\) in block row norm. A discrete Gronwall
argument over \(T\) steps gives global defect \(O(T^{-1})\). Consequently, if \(C_T^{[R]}\) is
the sampler output covariance,
\begin{equation}
\|C_T^{[R]}-\Sigma_0\|_{\mathrm{br}}
\le C\{a_1^2+\rho^R+T^{-1}\}=:C\Delta_{R,T}.
\label{eq:gaussian_covariance_total_error}
\end{equation}

For any window containing at most \(d=m_wd_f\) scalar coordinates, the operator norm of its principal
covariance error is at most the block row-sum bound in
\eqref{eq:gaussian_covariance_total_error}. Its target covariance has eigenvalues in a fixed
interval inherited from \(\Sigma_0\). When \(C\Delta_{R,T}\) is smaller than half the lower
endpoint, the centered-Gaussian KL formula and
\(x-\log(1+x)\le Cx^2\) give
\[
D_{\mathrm{KL}}\!\left(N(0,C_{T,I}^{[R]})\,\middle\|\,N(0,\Sigma_{0,I})\right)
\le C d\Delta_{R,T}^2.
\]
Pinsker yields \(C\sqrt d\,\Delta_{R,T}\), uniformly over the window location. If the small-error condition fails, enlarge \(C\)
using the fixed spectral lower bound so that \(C\sqrt d\,\Delta_{R,T}\ge1\); the trivial TV bound
then justifies the stated cap at one. Taking the maximum over
windows proves \eqref{eq:gaussian_local_sampler_rate}; using \(d=Ld_f\) proves
\eqref{eq:gaussian_full_sampler_rate}.
\end{proof}

\subsection{Full-TV versus local-window scaling in the Gaussian example}

The Gaussian Markov model also illustrates why the theorem separates full-video TV from
the normalized local-window discrepancy. If \(r\) is fixed and the Euler discretization error on each local
latent block is of order \(\alpha_T\), then the KL contribution over all \(L\) blocks scales as
\[
D_{\mathrm{KL}}^{\mathrm{full}}
\asymp
L\,\alpha_T,
\]
up to constants depending on the AR stability parameters. In contrast, the average local-window
KL scales as
\[
\frac1L\sum_{\ell=1}^L
D_{\mathrm{KL}}\!\left(
P_{\ell-r:\ell+r}\,\middle\|\,Q_{\ell-r:\ell+r}
\right)
\asymp
\alpha_T.
\]
One way to see this explicitly is to perturb each local conditional Gaussian transition by the
same small mean or covariance error. The chain rule for Gaussian KL adds the per-block
contributions in the full joint law, giving \(L\alpha_T\). In contrast, the local-window metric
averages the KL or TV proxies of \(O(1)\)-length marginals, so the same local perturbation remains
of order \(\alpha_T\) after averaging over window positions. Thus increasing \(L\) while keeping
the local dynamics fixed makes the full joint law harder to control, but does not change the
normalized local-window discrepancy. This sanity check matches the contrast between
Proposition~\ref{thm:vp_video_concrete} and Theorem~\ref{thm:gaussian_local_sampler}: global
accounting retains dimension accumulation, whereas the Gaussian fixed-window rate does not.

\subsection{Synthetic Gaussian sanity check}
\label{app:gaussian_sanity}

We propagate the exact output covariance of the coupled reverse Euler sampler rather than plotting
a theorem-matched proxy. For clean AR covariance \(\Sigma_0\), the script computes every noised
precision \(Q_{\tau_n}\), truncates it to radius \(R\), and applies
\[
C_{n-1}=G_nC_nG_n^\top+\bar\beta_nhI,
\qquad
G_n=I+h\beta(\tau_n)\{\tfrac12I-Q_{\tau_n}^{[R]}\},
\qquad C_T=I.
\]
Thus each reported KL compares the actual Gaussian output law of the implemented sampler with the
AR target. We use \(\rho=0.85\), four independent channels per frame, constant \(\beta=8\), and
observed radius two. Panel A varies \(L\in\{8,16,32,64,96,128\}\) at \(R=4,T=512\). Panel B
varies \(R\in\{0,1,2,3,4,5,6,8,10\}\) at \(L=64,T=512\). Panel C varies
\(T\in\{32,64,128,256,512,1024\}\) at \(L=64,R=10\).

Panel D directly probes hidden-error propagation. In a length-96, radius-two coupled sampler, it
adds the same constant score forcing of \(0.25\) per channel at one exterior frame throughout the
reverse path and computes the exact KL of the center-frame output as the perturbation distance
increases. The rapid decay is the finite-range influence effect quantified by
Theorem~\ref{thm:buffered_finite_propagation}. The ancillary results include all numerical values.
There is no Monte Carlo randomness. These
calculations illustrate the Gaussian theorem and are consistent with the leakage mechanism; they
do not test neural-model assumptions.

\begin{figure}[t]
\centering
\includegraphics[width=\linewidth]{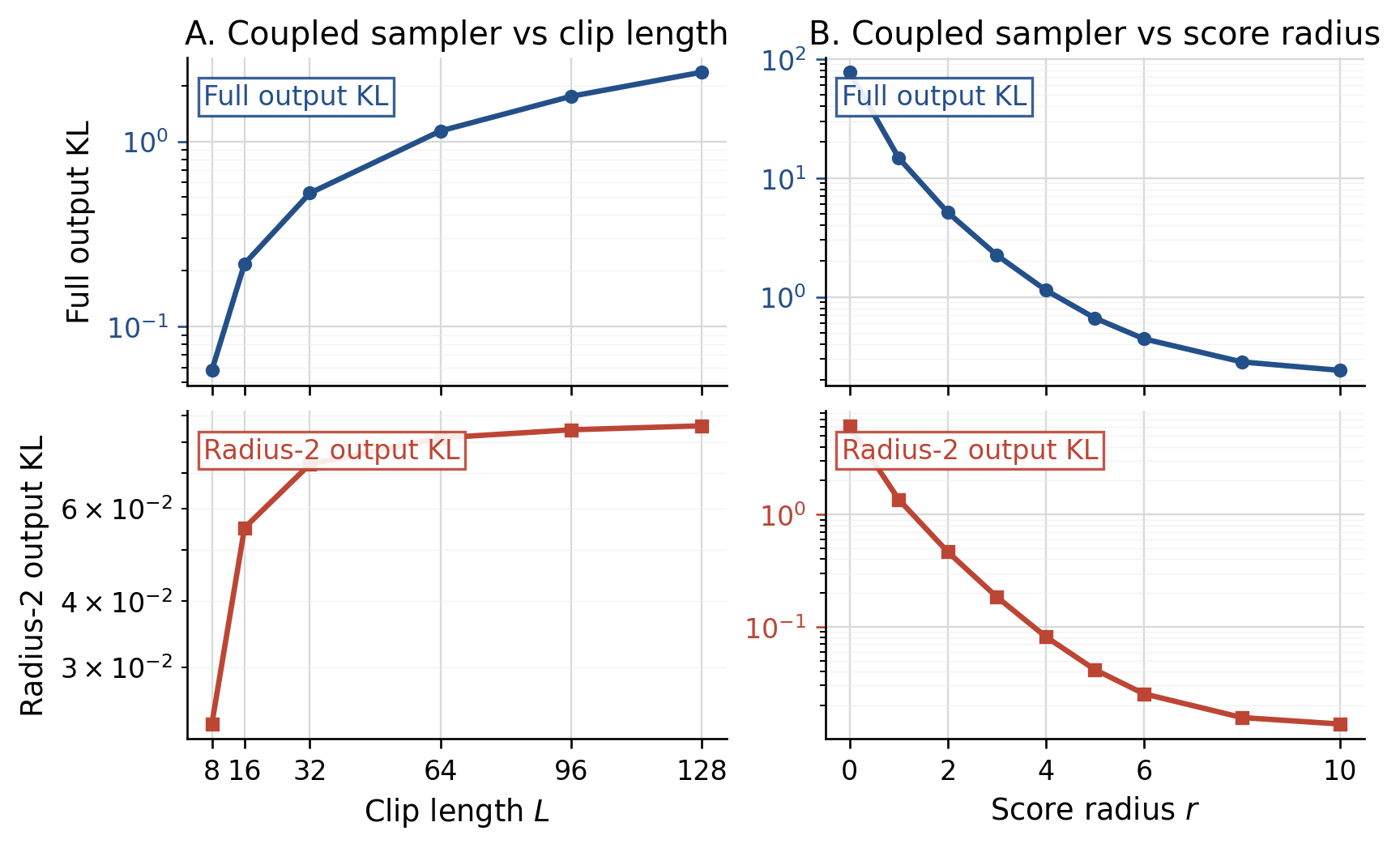}
\caption{Exact coupled-sampler output KL. Panel A varies clip length; Panel B varies score radius.
Full-joint and average radius-two output KL are shown on separate rows.}
\label{fig:gaussian_ar_sanity}
\end{figure}

\begin{figure}[t]
\centering
\includegraphics[width=\linewidth]{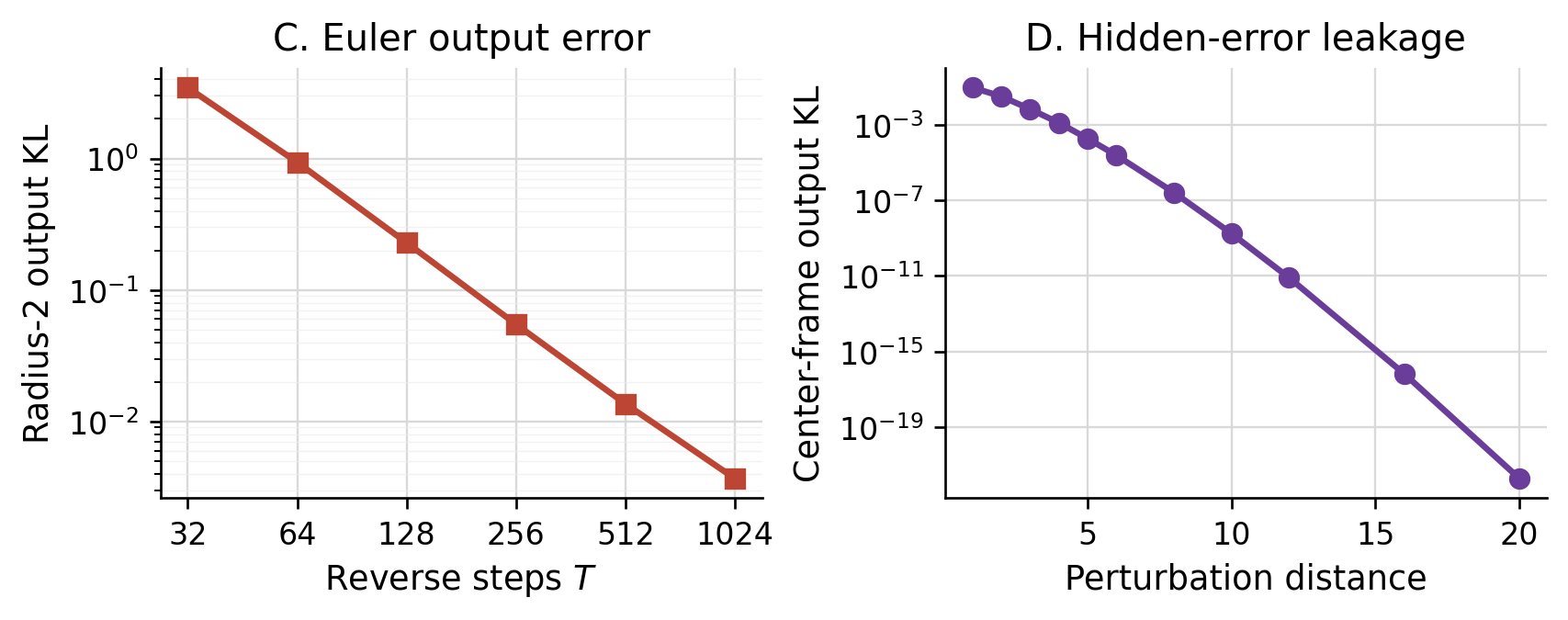}
\caption{Exact stability checks. Panel C varies the Euler step count. Panel D moves a persistent
exterior score perturbation away from the observed center frame.}
\label{fig:gaussian_reverse_stability}
\end{figure}

\subsection{Learned nonlinear temporal-score diagnostic}
\label{app:learned_diagnostic}

\paragraph{Target and exact scores.}
The learned diagnostic uses a stationary, non-Gaussian process for which both the full and local
scores remain exactly evaluable. Draw a regime \(K\) uniformly from \(\{0,1\}\), let
\(Z_1\sim N(0,I_2)\), and, conditional on \(K=k\), generate
\[
 Z_\ell=A_kZ_{\ell-1}+\eta_\ell,
 \qquad \eta_\ell\overset{\mathrm{iid}}{\sim}N(0,I_2-A_kA_k^\top),
\]
where
\[
A_0=\begin{pmatrix}0.72&0.12\\-0.08&0.58\end{pmatrix},\qquad
A_1=\begin{pmatrix}0.50&-0.22\\0.16&0.70\end{pmatrix}.
\]
Both matrices are stable and the stated innovation covariances are positive definite, so every
frame has covariance \(I_2\), while the two regimes have different temporal dynamics. Under the
constant-
\(\beta\) VP schedule with \(\beta=6\),
\(X_\tau=\alpha_\tau Z+\sigma_\tau\xi\),
\(\alpha_\tau=e^{-3\tau}\), and \(\sigma_\tau^2=1-e^{-6\tau}\). If
\(\Sigma_k^{(L)}\) is the length-\(L\) covariance in regime \(k\), then
\[
q_\tau^{(L)}=\frac12\sum_{k=0}^1N(0,\Sigma_{k,\tau}^{(L)}),\qquad
\Sigma_{k,\tau}^{(L)}=\alpha_\tau^2\Sigma_k^{(L)}+\sigma_\tau^2I.
\]
Consequently, with posterior responsibility
\(\pi_{k,\tau}(x)\propto
|\Sigma_{k,\tau}^{(L)}|^{-1/2}
\exp\{-x^\top(\Sigma_{k,\tau}^{(L)})^{-1}x/2\}\), the full score is
\[
s_\tau(x)=-\sum_{k=0}^1\pi_{k,\tau}(x)
 (\Sigma_{k,\tau}^{(L)})^{-1}x.
\]
The local radius-\(r\) score at frame \(j\), denoted \(s_{\tau,j}^{(r)}\), is given by the same
formula using the marginal covariance on \(W_{j,r}=\{j-r,\ldots,j+r\}\) and retaining its center
block. It is also the conditional projection
\(\mathbb E[s_{\tau,j}(X_\tau)\mid X_{\tau,W_{j,r}}]\). The responsibilities depend on the
observed sample, making these exact scores nonlinear despite the Gaussian conditional regimes.

\paragraph{Architecture and training.}
For radii \(r\in\{0,1,2,4,8,16\}\), we train a shared-form Conv1d score network whose active
kernel slice has width \(2r+1\), so its center output has exact radius \(r\). All variants use a
48-channel architecture: a temporal convolution of the two
noisy coordinates and the features \((\tau,\alpha_\tau,\sigma_\tau)\), then one hidden pointwise
convolution; each is followed by SiLU, and a final pointwise layer emits two coordinates. The
network predicts a residual around
the high-noise score \(-x\). Training uses 33-frame clips, the center-frame denoising-score target,
uniform \(\tau\sim U[0.02,1]\), and the \(\sigma_\tau^2\)-weighted denoising-score loss. Each run
uses 1,000 AdamW updates, batch size 256, learning rate \(2\times10^{-3}\), weight decay
\(10^{-5}\), and gradient-norm clipping at one. Every 100 updates we checkpoint against four
fixed validation batches and retain the best checkpoint. Seeds 11, 29, and 47 determine the three
independent initializations and data streams.

\paragraph{Projection decomposition.}
On the center frame of length-64 clips, define
\begin{align*}
T_r&=\int_{.02}^{1}\mathbb E\|s_{\tau,j}-s_{\tau,j}^{(r)}\|^2\,d\tau,
&
A_{r,m}&=\int_{.02}^{1}\mathbb E\|\hat s_{\tau,j}^{(r,m)}-s_{\tau,j}^{(r)}\|^2\,d\tau,\\
G_{r,m}&=\int_{.02}^{1}\mathbb E\|\hat s_{\tau,j}^{(r,m)}-s_{\tau,j}\|^2\,d\tau.
\end{align*}
Because both \(\hat s^{(r,m)}\) and \(s^{(r)}\) are measurable with respect to the radius-\(r\)
window, orthogonality of conditional expectation gives the population identity
\(G_{r,m}=T_r+A_{r,m}\). We estimate the integrals on the 41-point grid
\(\tau_u=.02+.98u^2\), \(u\in\{0,1/40,\ldots,1\}\), by trapezoidal quadrature using 1,024
shared clean/noise draws. Thus \(T_r\) is an exact-score \emph{Monte Carlo estimate}, not a
closed-form integral. Its uncertainty is the standard error across per-sample integrated errors;
the uncertainty for \(A\) and \(G\) in Table~\ref{tab:learned_score_decomp} is the standard
deviation across three training seeds (the result file also records each run's Monte Carlo
standard error).

\begin{table}[t]
\centering
\small
\begin{tabular}{c|c|c|c|c}
\hline
\(r\) & \(T_r\) (MC SE) & \(A_r\) (seed SD) & \(G_r\) (seed SD) & max. identity gap \\
\hline
0  & .13277 (.00388) & .00039 (.00027) & .13313 (.00034) & .06\% \\
1  & .01934 (.00064) & .00828 (.00061) & .02730 (.00071) & 1.56\% \\
2  & .00989 (.00040) & .01344 (.00096) & .02360 (.00134) & 2.98\% \\
4  & .00718 (.00038) & .01455 (.00508) & .02164 (.00493) & 1.21\% \\
8  & .00485 (.00030) & .01940 (.00190) & .02459 (.00213) & 2.52\% \\
16 & .00240 (.00023) & .02551 (.00172) & .02788 (.00159) & 1.00\% \\
\hline
\end{tabular}
\caption{Integrated center-frame score errors. Entries for \(A\) and \(G\) are across-seed means
(SD). The identity gap is
\(|G-T-A|/G\) for the worst seed at each radius.}
\label{tab:learned_score_decomp}
\end{table}

The structural tail falls by a factor of 55 from radius zero to 16. The learned total error falls
by a factor of 6.2 from radius zero to its minimum at radius four and then rises as approximation
error dominates. This controlled example therefore exposes the structural-versus-estimation
tradeoff rather than conflating the two errors. The projection identity holds to within 2.98\% in
every run, providing an independent numerical check on the exact-score and evaluation code.

\paragraph{Coupled reverse leakage.}
We next use the learned radius-four model in a coupled Euler reverse sampler. For each seed and
each length \(L\in\{64,96\}\), 96 initial states are drawn exactly from \(q_1^{(L)}\). Baseline
and perturbed chains share these initial states and every Gaussian increment, take 64 equal steps
from \(\tau=1\) to \(\tau=0.02\), and differ only by a constant score forcing of 0.25 in the first
coordinate of every frame outside the buffered center window \(J^b\). Here \(J\) has radius one
and \(b\in\{0,1,2,4,6,8,12,16\}\). The primary statistic is the paired RMS displacement over the
six coordinates in \(J\). Table~\ref{tab:learned_leakage} reports its mean and standard deviation
across the three training seeds. For each run, the ancillary results also report the delta-method
standard error from the 96 paired squared displacements. We also compute the plug-in energy
statistic
\(2\overline{\|X-Y\|}-\overline{\|X-X'\|}-\overline{\|Y-Y'\|}\), with a 64-replicate paired
bootstrap standard error.

\begin{table}[t]
\centering
\small
\begin{tabular}{c|c|c}
\hline
\(b\) & RMS, \(L=64\) & RMS, \(L=96\) \\
\hline
0  & \(1.911{\times}10^{-1}\;(1.44{\times}10^{-2})\) & \(1.908{\times}10^{-1}\;(1.41{\times}10^{-2})\) \\
1  & \(8.378{\times}10^{-2}\;(1.55{\times}10^{-2})\) & \(8.374{\times}10^{-2}\;(1.53{\times}10^{-2})\) \\
2  & \(3.585{\times}10^{-2}\;(9.53{\times}10^{-3})\) & \(3.577{\times}10^{-2}\;(9.43{\times}10^{-3})\) \\
4  & \(6.127{\times}10^{-3}\;(2.24{\times}10^{-3})\) & \(6.172{\times}10^{-3}\;(2.22{\times}10^{-3})\) \\
6  & \(9.841{\times}10^{-4}\;(4.40{\times}10^{-4})\) & \(9.866{\times}10^{-4}\;(4.34{\times}10^{-4})\) \\
8  & \(1.379{\times}10^{-4}\;(7.96{\times}10^{-5})\) & \(1.391{\times}10^{-4}\;(7.93{\times}10^{-5})\) \\
12 & \(2.219{\times}10^{-6}\;(1.67{\times}10^{-6})\) & \(2.224{\times}10^{-6}\;(1.71{\times}10^{-6})\) \\
16 & \(3.468{\times}10^{-8}\;(1.89{\times}10^{-8})\) & \(3.532{\times}10^{-8}\;(1.84{\times}10^{-8})\) \\
\hline
\end{tabular}
\caption{Observed-window paired RMS shift (mean; across-seed SD) under exterior forcing.}
\label{tab:learned_leakage}
\end{table}

The RMS displacement falls from \(.191\) to \(2.22\times10^{-6}\) by \(b=12\), nearly five orders,
and the length-64 and length-96 curves nearly coincide. The \(b=16\) RMS of roughly
\(3.5\times10^{-8}\) and corresponding tiny energy statistic are near float32 inference resolution,
so we show them as numerical-floor diagnostics rather than use them to quantify physical decay.
A radius-zero control has
exactly zero observed-window displacement at buffers zero, four, and eight, as required by its
computational graph. On the fixed radius-four, seed-11 model, forcing amplitudes 0.125, 0.25, and
0.5 give RMS values \((.09399,.002547,4.47\!\times\!10^{-5})\),
\((.1901,.005045,8.85\!\times\!10^{-5})\), and
\((.3867,.009658,1.61\!\times\!10^{-4})\) at buffers \((0,4,8)\), respectively. At buffer four,
32, 64, and 128 Euler steps give .00421, .00504, and .00544. The forcing controls support the
qualitative buffer decay; the single-buffer step check instead shows that its finite-step magnitude
is not numerically converged.

\begin{figure}[t]
\centering
\includegraphics[width=\linewidth]{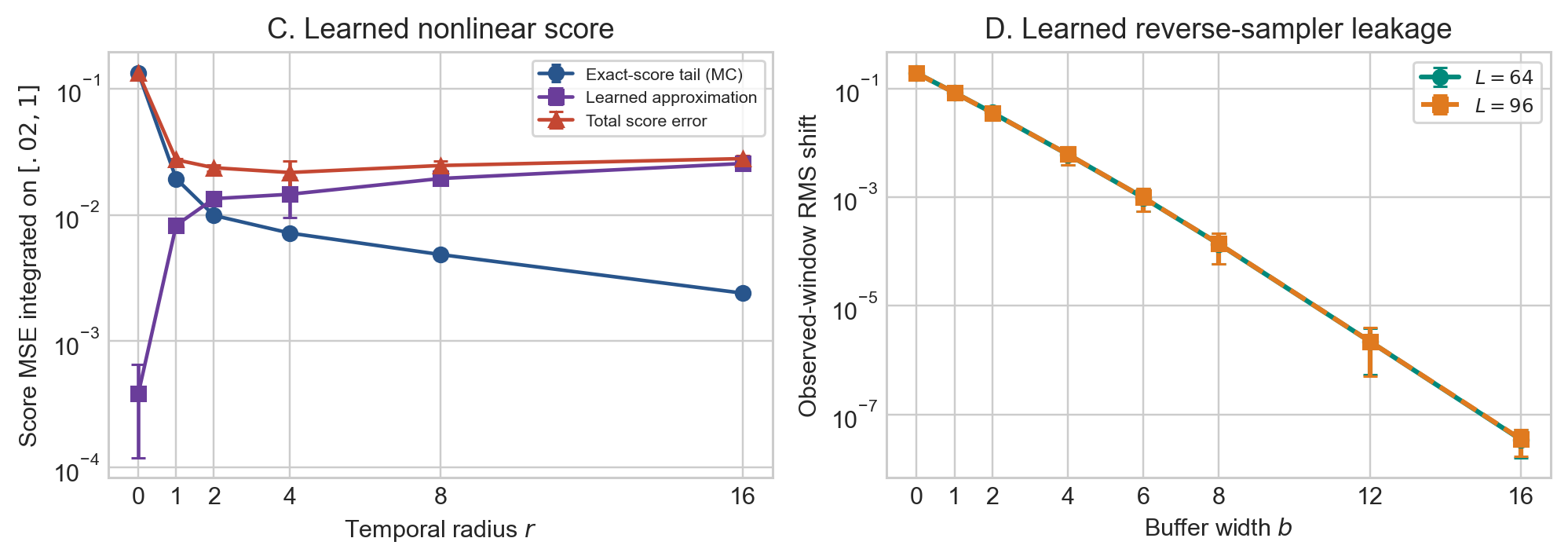}
\caption{Learned nonlinear diagnostic. Left: exact-score projection tail, learned approximation
error, and total score error versus radius. Right: observed-window leakage under exterior score
forcing. Exact-tail bars are Monte Carlo standard errors; learned-error and leakage bars are
across-seed standard deviations. The \(b=16\) leakage point is near float32 inference resolution.}
\label{fig:learned_temporal_diagnostics}
\end{figure}

\paragraph{Scope.}
All score integrals cover only \([0.02,1]\), and the leakage sampler terminates at diffusion time
0.02 (the target endpoint is \(q_{0.02}\)), not at \(q_0\). The paired RMS and empirical energy
statistic are sensitivity diagnostics, not
total variation estimates. This is a controlled mechanism check with a nonlinear learned score,
not an evaluation of a modern video generator. Finally, the observed decay with buffer is only
qualitatively consistent with finite propagation: it is not an empirical verification of the
theorem's Poisson/factorial rate. The ancillary materials include the code and complete numerical
results for this diagnostic.

\section{Extended Related Work}
\label{app:extended_related_work}

\paragraph{Diffusion-model convergence.}
Diffusion and score-based models build on score matching and denoising-score estimation
\citep{hyvarinen2005score,vincent2011denoising,song2019ncsn}, nonequilibrium/noising generative
models \citep{sohldickstein2015deep}, and continuous-time reverse-SDE formulations
\citep{song2021sde,anderson1982reverse,haussmann1986time}. Algorithmic developments include
DDPM and improved DDPM objectives, DDIM, variational diffusion, probability-flow/ODE samplers,
EDM-style design choices, and fast ODE solvers
\citep{ho2020ddpm,nichol2021improved,song2020ddim,song2021sde,kingma2021variational,
karras2022edm,lu2022dpmsolver,zhang2023fast,zhao2023unipc}. Non-asymptotic
analyses now cover score-based SDE samplers, DDPM-type samplers, probability-flow ODEs, and
deterministic samplers under increasingly refined score-error and discretization assumptions
\citep{lee2022polynomial,benton2024dlinear,chen2023sampling,conforti2025kl,li2024towards,
li2024sharp_pfode,li2024oddt,gao2025pfode,li2024unified}.
Several works further show how diffusion sampling can adapt to manifold or intrinsic dimension
\citep{debortoli2022manifold,chen2023lowdim,potaptchik2024linear,azangulov2024highdim}. Our result
is complementary: it does not improve the generic sampler rate, but identifies how temporal
locality changes error accumulation under full-video versus local metrics.
Our nonuniform-grid calculation is likewise a schedule-robustness extension of the same argument,
rather than a sharper generic sampler bound. Forward-marginal score accuracy also does not by
itself guarantee stable Euler trajectories, even for bounded globally Lipschitz neural denoisers
\citep{zhou2026stability}; this is why our learned-score decomposition retains an explicit
sampler-path transfer module rather than inferring it from smoothness.

\paragraph{Localized diffusion theory.}
\citet{gottwald2025localized} study sparse graphical-model structure, identify the
conditional-expectation local score projection used here, prove exponential localization error
under strong log-concavity, and derive statistical guarantees for learned full-law samplers. Their
analysis omits time discretization and does not ask whether residuals on an observed coordinate set
control that set's output marginal under a coupled global sampler. \citet{fu2025diffusiontransformer}
instead connect diffusion-transformer approximation and distribution learning to spatiotemporal
Gaussian-process structure, while \citet{kamb2025analytic} use local and equivariant score models
to explain creative patch recombination in image diffusion. Empirical and information-theoretic
work further links learned locality to local empirical denoisers, dataset correlations, and
phase-dependent failures \citep{niedoba2025mechanistic,lukoianov2025locality,hu2025phases}, while
work in supervised graph learning distinguishes the effects of neighbor fan-out and batch size on
convergence and generalization \citep{liu2026fullgraph}.

The closest contemporaneous result is \citet{xi2026local}, who distinguish global error from
fixed-patch accuracy and prove a size-uniform bounded-Lipschitz comparison under assumed dynamic
quasi-locality of the exact reverse process and spatially weighted error along learned rollouts.
We do not claim priority for that metric distinction or for finite-speed influence. Their result
is continuous-time, uses a weak metric, and assumes a gradient-sensitivity form of dynamic
quasi-locality for the exact reverse semigroup. Our drift-perturbation path-TV corollary is an
operational analogue, not a verification of that assumption. Our
different contribution is to show an exact VP hidden-coordinate failure of coordinate-restricted
residual control, then derive a local-TV comparison through a full-state row hybrid and
coalescing control. The comparison exposes a buffer-interior forward-law residual and an exterior
distribution-shift factor. In the Gaussian AR class, we additionally verify the required
stability for the implemented discrete Euler sampler and obtain local TV uniformly in clip
length. This is a narrower novelty claim than score localization or local-marginal analysis in
general.

\paragraph{What is different here.}
Generic VP/DDPM convergence bounds apply to the entire video as a vector in \(\mathbb R^{Ld_f}\).
Intrinsic-dimension diffusion theory can reduce ambient dimension under manifold-type assumptions,
but it does not by itself distinguish a local temporal marginal from the full joint video law.
Video-generation papers, in turn, emphasize temporal consistency empirically but do not give a
distributional comparison that isolates when hidden-coordinate errors can enter a fixed temporal
window. The main technical distinction of this paper is therefore not a new black-box sampler
rate; it is the obstruction-and-repair pair for local TV, together with a discrete Gaussian class
in which the required stability is verified rather than assumed.

\paragraph{Video diffusion and temporal coherence.}
Modern video diffusion models extend image diffusion with cascaded, latent, and space-time
architectures \citep{ho2022video,singer2022makeavideo,ho2022imagenvideo,villegas2022phenaki,
zhou2022magicvideo,luo2023videofusion,he2022latentvideo,blattmann2023videoldm,
esser2023structure,khachatryan2023text2videozero,wu2023tuneavideo,blattmann2023stablevideo,
guo2024animatediff,zhang2023show1,bartal2024lumiere};
surveys emphasize temporal consistency and long-video coherence as persistent challenges
\citep{melnik2024videodiffsurvey}. Existing convergence theory usually treats the generated object
as one vector and therefore does not distinguish a fixed-window law from the full joint law. We
model the score as a temporally structured operator and ask when local dynamics control the former;
perceptual coherence and semantic consistency remain outside the formal metric.

\paragraph{Mathematical tools and temporal locality.}
The proof uses standard stochastic-analysis and probability-metric ingredients: reverse-time
diffusions, Girsanov perturbation, Euler--Maruyama discretization, data processing, Pinsker-type
inequalities, and product-measure accumulation \citep{anderson1982reverse,haussmann1986time,
oksendal2003sde,kloeden1992numerical,gibbs2002probability}. The temporal-locality assumptions are
closer in spirit to graphical-model or Markov-random-field locality
\citep{besag1974spatial,lauritzen1996graphical} than to architecture claims about existing video
generators. The Gaussian example uses classical and modern matrix-localization results for banded
or localized matrices \citep{demko1984decay,benzi2007decay}.
The added reverse-sampler contribution is the combination of a full-state row hybrid, a
controlled-hybrid exterior residual law, and an innovation-KL Euler argument whose Duhamel
expansion has an exact finite-step cutoff.

\end{document}